\documentclass[10pt,a4paper]{article}

\usepackage[a4paper,textwidth=156mm,textheight=242mm,centering]{geometry}
\usepackage{amsmath,amssymb,amsthm}
\usepackage{booktabs,placeins,array,graphicx,xcolor}
\usepackage[authoryear,round]{natbib}
\definecolor{linkblue}{rgb}{0.0,0.22,0.65}
\usepackage[unicode,colorlinks=true,linkcolor=linkblue,citecolor=linkblue,urlcolor=linkblue]{hyperref}

\AtBeginDocument{\let\cite\citep}
\let\oldtabular\tabular
\renewcommand{\tabular}{\small\oldtabular}

\newcommand{\RR}{\mathbb{R}}
\newcommand{\Lip}{\operatorname{Lip}}

\newtheorem{theorem}{Theorem}[section]
\newtheorem{lemma}[theorem]{Lemma}
\newtheorem{proposition}[theorem]{Proposition}
\newtheorem{corollary}[theorem]{Corollary}
\newtheorem{assumption}[theorem]{Assumption}
\theoremstyle{remark}
\newtheorem{remark}[theorem]{Remark}

\title{\textbf{Unifying and Explaining Modern Neural Networks via\\ Neural Flows and Operator Splitting}}

\author{
Shuang Chen$^{1}$,\quad Juncai He$^{2,*}$,\quad Xue-Cheng Tai$^{3,*}$\\[8pt]
\small $^{1}$Qiuzhen College, Tsinghua University, Haidian District, Beijing 100084, China\\
\small $^{2}$Yau Mathematical Sciences Center, Tsinghua University, Haidian District, Beijing 100084, China\\
\small $^{3}$NORCE Norwegian Research Centre, Fantoftvegen 38, 5072 Bergen, Norway\\[4pt]
\footnotesize E-mail: \texttt{chenshuang24@mails.tsinghua.edu.cn}, \texttt{jche@tsinghua.edu.cn}, \texttt{xtai@norceresearch.no}\\
\footnotesize $^{*}$Corresponding authors.
}
\date{}

\begin{document}

\maketitle

\begin{abstract}
In this work, we present a unified framework for deriving and analyzing various neural network architectures through operator splitting of a common neural flow. We first develop four semi-implicit schemes for a separation-structured neural flow that recover the layer structures of plain feedforward networks, weighted residual networks, two-operator residual modules, and post-activation ResNets. Notably, whereas existing neural ordinary differential equation frameworks rely on unactivated outer skip connections, our fourth scheme provides, to the best of our knowledge, the first consistent differential-equation discretization of the original post-activation residual architecture. In those schemes, each implicit nonlinear stage induces a resolvent activation whose scale is proportional to the time step. We further identify the matching conditions on the effective affine coefficients required for the four schemes to approximate the same continuous flow. For globally Lipschitz, dissipative nonlinearities and bounded coefficients that are Lipschitz continuous in time, we further establish stability and first-order global convergence. If the nonlinearity is also continuously differentiable, we show that each layer Jacobian approaches the identity at first order in the time step, yielding depth-independent upper and lower bounds on the singular values of the full latent-state Jacobian at fixed total time. Step-refinement experiments confirm the predicted Jacobian scaling for resolvent activations, whereas deviations from the identity remain evident for the fixed activations tested. Numerical experiments on four partial differential equation benchmarks demonstrate that residual updates and resolvent-inspired activations can improve long-horizon prediction accuracy for the Navier--Stokes and magnetohydrodynamics equations. Matched-budget comparisons with Flowers and Walrus on magnetohydrodynamics further reveal that model rankings depend on the prediction horizon.

\end{abstract}

\section{Introduction}
\label{sec:intro}

Deep neural network architectures, spanning classical feedforward layers, residual blocks~\cite{he2016deep,he2016preact}, and modern multiscale neural operators~\cite{li2021fourier,kovachki2023neural,he2024mgno}, are usually formulated either by prescribing a discrete layer map directly, as in $z^{\ell+1} = \sigma(W^\ell z^\ell + b^\ell)$, or by specifying a continuous-time ordinary differential equation (ODE) whose flow is integrated numerically, as in residual networks and neural ODEs~\cite{e2017proposal,haber2018stable,chen2018neuralode}. However, existing continuous-time frameworks based on composition-structured neural ODEs, $\dot z = \sigma(\mathcal W_t z + b_t)$, exhibit an inherent structural gap: their standard explicit, Runge--Kutta, or multi-step discretizations take the additive form $z^{\ell+1} = z^\ell + h F_\ell(z^\ell)$, which always places an unactivated identity skip outside the nonlinearity. Consequently, existing continuous-time ODE interpretations effectively describe the later pre-activation residual variant~\cite{he2016preact} while leaving out many widely used architectures, including plain feedforward networks $z^{\ell+1} = \sigma(W^\ell z^\ell + b^\ell)$ and the original post-activation ResNet blocks $z^{\ell+1} = \sigma(z^\ell + h \mathcal W_2^\ell \sigma(\mathcal W_1^\ell z^\ell + b_1^\ell) + h b_2^\ell)$ introduced by~\citet{he2016deep}; indeed, wrapping a fixed activation $\sigma$ outside $z^\ell + h F_\ell(z^\ell)$ yields $\sigma(z^\ell + O(h)) \to \sigma(z^\ell) \neq z^\ell$ as $h \to 0$, violating even zero-order consistency.

The separation structure originated in the continuous control formulation of PottsMGNet~\cite{tai2024pottsmgnet}.
\citet{chen2026neural} generalized this formulation to an abstract framework for neural networks and neural operators and showed that semi-implicit splitting recovers plain feedforward layers.
We adopt the finite-dimensional \emph{separation-structured neural flow}
\begin{equation}\label{eq:1}
\frac{dz}{dt} = \mathcal L_t z + c_t + \alpha_t \psi(z),
\qquad z(0) = \mathcal P v, \quad t \in (0, T],
\end{equation}
where the affine term $\mathcal L_t z + c_t$ and the nonlinear map $\alpha_t \psi(z)$ are additively separated.
A broad class of linear-operator-based feedforward, residual, and neural-operator architectures---including MLP, CNN, FNO, and MgNO hidden layers (detailed for Scheme~I in Appendix~\ref{app:schemeI-instantiations}), as well as multiscale encoder--decoder architectures such as PottsMGNet and UNet~\cite{tai2024pottsmgnet,tai2025mathematical}---can be obtained as time discretizations of~\eqref{eq:1}. In this paper, we focus on four semi-implicit operator-splitting schemes (Schemes~I--IV, derived in Section~\ref{sec:splitting-schemes}) that yield plain feedforward layers~\eqref{eq:layerI}, weighted residual layers~\eqref{eq:layerII}, two-operator residual modules~\eqref{eq:layerIII}, and post-activation residual blocks~\eqref{eq:layerIV}.

Splitting the affine and nonlinear terms~\cite{Glowinski2016} makes the placement of the activation part of the time discretization. The implicit nonlinear substep acts on the output of an affine update in a plain feedforward layer and can act on the state after residual addition in a post-activation residual block. Section~\ref{sec:splitting-schemes} shows how these layer forms arise from~\eqref{eq:1}.

\subsection{Related Work}
\label{sec:related-work}

To situate our framework within the broader literature, we briefly review three lines of research that intersect in this paper: dynamical-systems formulations of deep networks, operator splitting and implicit activations, and neural operators for scientific machine learning.

\paragraph{Dynamical systems and continuous-time neural networks.}
Interpreting residual networks~\cite{he2016deep,he2016preact} as forward Euler discretizations of ODEs was articulated by \citet{e2017proposal}, \citet{li2017flow}, and \citet{haber2018stable}, motivating stability analyses via continuous-time well-posedness, multilevel dynamics~\cite{chang2018multilevel}, and partial differential equation (PDE) analogies~\cite{ruthotto2020pde}. Subsequent work linked multi-step and Runge--Kutta integrators to structured deep architectures~\cite{lu2018beyond}, introduced continuous-depth neural ODEs trained via adjoint sensitivities~\cite{chen2018neuralode}, developed dynamical-systems and control perspectives on approximation~\cite{li2023deep,ruizbalet2023neuralode}, and established variational $\Gamma$-convergence of deep residual networks in the infinite-depth limit~\cite{thorpe2023deep}. Semi-implicit operator splitting of the separation-structured flow~\eqref{eq:1} treats the affine and nonlinear terms separately and yields feedforward and residual layer maps with resolvent activations.

\paragraph{Operator splitting and implicit activations.}
Operator splitting is a classical framework for decomposing stiff or composite evolution equations into simpler explicit and implicit substeps~\cite{hairer1996ode2,lu1992parallel,Glowinski2016,macnamara2016splitting}, and has recently been used to give mathematical derivations of encoder--decoder and UNet architectures~\cite{tai2024pottsmgnet,tai2025mathematical}. In parallel, convex and monotone operator theory~\cite{bauschke2017convex} has shown that many standard neural activations are proximal maps or averaged resolvents of maximal monotone operators, enabling fixed-point characterizations and tight Lipschitz certificates for layered networks~\cite{combettes2020vi,combettes2020lipschitz}. Related implicit-layer models, including deep equilibrium models~\cite{bai2019deq} and monotone operator equilibrium networks~\cite{winston2020mon}, solve an equilibrium equation across an entire network block. By contrast, our schemes apply explicit affine updates together with stage-scaled implicit resolvents inside finite-depth operator-splitting steps, yielding closed-form feedforward and residual layer maps with explicit $O(h)$ convergence and $I + O(h)$ layer Jacobians.

\paragraph{Neural operators for scientific machine learning.}
Learning solution operators for time-dependent PDEs has driven rapid progress in scientific machine learning, from DeepONets~\cite{lu2021learning}, Fourier neural operators~\cite{li2021fourier,kovachki2023neural}, and multigrid neural operators (MgNO)~\cite{he2024mgno} to depth-scalable and ODE-based neural operators~\cite{he2025self,li2026deep} as well as large-scale physics benchmarks and foundation models such as The Well~\cite{ohana2024well,well-mhd}, Flowers~\cite{muser2026flowers}, and Walrus~\cite{mccabe2025walrus}. Because autoregressive rollouts repeatedly compose a learned update map, small differences in block structure and activation dissipativity can strongly influence long-horizon error accumulation. Our empirical study embeds the derived update structures and resolvent-inspired activations into both one-dimensional convolutional networks and two-dimensional MgNO backbones, testing how architectural and activation choices interact on fixed-time PDE prediction and multi-step turbulent fluid rollouts.

\subsection{Motivation and Contributions}
\label{sec:contributions}

PottsMGNet combined operator splitting and multigrid discretization of a continuous control model to derive encoder--decoder architectures~\cite{tai2024pottsmgnet}. \citet{chen2026neural} generalized the separation structure of that model to an abstract framework for neural networks and neural operators. Their feedforward construction applies an explicit affine step followed by an implicit nonlinear step, whose solution defines the activation. We use this construction as Scheme~I.

We derive three residual discretizations of the separation-structured flow~\eqref{eq:1}, yielding weighted residual, six-step two-operator residual, and post-activation residual layers (Schemes~II--IV). Notably, to the best of our knowledge, Scheme~IV provides the first consistent differential-equation discretization of the original post-activation ResNet block of~\citet{he2016deep}. For all four schemes, we give the stage scales of the resolvent activations and identify the effective affine coefficients that must agree for the schemes to approximate the same flow when the nonlinear term is held fixed.

\begin{itemize}
    \item We prove well-posedness of the implicit stages and \textbf{stability and first-order convergence} for all four schemes under globally Lipschitz dissipative nonlinearities and bounded, time-Lipschitz coefficients (Section~\ref{sec:convergence}). For Schemes~I--III, we also prove first-order convergence for the logarithmic nonlinearity $\psi(z) = -\log z$ and establish the locally uniform ReLU limit of its implicit activation (Appendix~\ref{app:log-convergence}), with concrete MLP, CNN, FNO, and MgNO hidden-layer instantiations detailed in Appendix~\ref{app:schemeI-instantiations}.
    \item We establish \textbf{depth-independent bounds on latent-state sensitivity} when the nonlinearity is also continuously differentiable. Each layer Jacobian is $I + O(h)$, and the singular values of the full latent-state Jacobian are bounded above and away from zero as depth increases at fixed $T = Lh$, in contrast to fixed-activation and unscaled classical networks (Section~\ref{sec:jacobian} and Appendices~\ref{app:jacobian-proofs} and~\ref{app:skip-jacobian-comparison}).
    \item In \textbf{depth- and step-refinement tests}, we hold the continuous coefficients fixed and verify both depth-independent singular-value stability of the full composed Jacobian across depths up to $L = 512$ (contrasted with vanishing or exploding Jacobians in ordinary fixed-activation networks) and $O(h)$ single-layer scaling. In \textbf{PDE benchmarks}, we train fixed-depth networks to assess the effects of update structure and activation on fixed-time prediction for Burgers and advection and on autoregressive rollouts for periodic Navier--Stokes and four-plane MHD. The MHD benchmark includes matched-budget comparisons with Flowers and Walrus (Section~\ref{sec:numerics}).
\end{itemize}

\section{Neural Flow Framework and Separation-Structured Equation}
\label{sec:framework}

This section introduces the mathematical setting used throughout the paper. We specify the finite-dimensional state spaces and lifting/readout operators, formulate the separation-structured neural flow, define the stage-scaled resolvent activation, and summarize the effective affine terms that relate the four discrete schemes to a common continuous equation.

Let $\mathcal X = \RR^{d_{\mathrm{in}}}$ and $\mathcal Y = \RR^{d_{\mathrm{out}}}$ be finite-dimensional Hilbert spaces, and let $\mathcal Z = \RR^d$ denote the latent state space (where, in multichannel or spatial settings, $d = mD$ may represent $D$ blocks of dimension $m$). Define a linear lifting operator $\mathcal P \in \mathcal L(\mathcal X, \mathcal Z)$ and a linear readout operator $\mathcal R \in \mathcal L(\mathcal Z, \mathcal Y)$. Throughout the theoretical analysis, $\|\cdot\|$ denotes the Euclidean norm on vectors and its induced spectral norm on linear operators.

The \emph{separation-structured neural flow} evolves according to
\begin{equation}\label{eq:sep-flow}
\frac{dz}{dt} = \mathcal L_t z + c_t + \alpha_t \psi(z), \qquad t \in (0, T],
\end{equation}
with initial state $z(0) = \mathcal P v$ for an input $v \in \mathcal X$ and network output $\mathcal R z(T)$. Here $\mathcal L_t$ is a linear operator on $\RR^d$, $c_t \in \RR^d$ is a bias vector, $\alpha_t \ge 0$ is a scalar coefficient, and $\psi : \RR^d \to \RR^d$ is a nonlinear map defined on the full state space (either componentwise or coupled). The convergence proof requires global Lipschitz continuity and dissipativity of $\psi$, while the Jacobian bounds additionally assume continuous differentiability; when $\alpha_t = 0$, the nonlinear substep is omitted.

To construct finite-depth neural networks, we discretize~\eqref{eq:sep-flow} on a uniform grid with step size $h = \Delta t = T/L$ and time levels $t_\ell = \ell h$ for $\ell = 0, 1, \ldots, L$. Freezing $\alpha^\ell = \alpha_{t_\ell}$, we define the step-dependent implicit activation at stage scale $\gamma \ge 0$ as the resolvent
\begin{equation}\label{eq:implicit-relation}
\sigma_\gamma^\ell = (I - \gamma \alpha^\ell \psi)^{-1}.
\end{equation}
The input state $z_{\mathrm{in}}$ and output state $z_{\mathrm{out}} = \sigma_\gamma^\ell(z_{\mathrm{in}})$ of an implicit nonlinear stage satisfy
\begin{equation}\label{eq:implicit-eq}
z_{\mathrm{out}} = z_{\mathrm{in}} + \gamma \alpha^\ell \psi(z_{\mathrm{out}}).
\end{equation}
In the four schemes developed below, $\gamma$ takes the values $h$, $2h$, $2h/3$, and $h$, respectively; thus a single continuous nonlinearity $\psi$ induces distinct activation maps at different stage scales. Well-posedness and quantitative estimates for $\sigma_\gamma^\ell$ are established in Section~\ref{sec:convergence}.

At a fixed resolution with $\gamma\alpha^\ell > 0$, an invertible activation determines the nonlinear map $\psi$ through the resolvent relation~\eqref{eq:implicit-relation}. For the convergence and Jacobian analyses, we fix $\psi$ and the continuous coefficients. The activation then varies with the stage size as the time step tends to zero.

Although all four discretizations arise from~\eqref{eq:sep-flow}, they correspond to different parameterizations of the effective affine term:
\begin{equation}\label{eq:drifts}
\begin{array}{c|cc}
\text{Scheme} & \mathcal L_t & c_t \\\hline
\mathrm{I}   & \mathcal W_t & b_t \\
\mathrm{II}  & \mathcal W_t - \lambda I & b_t \\
\mathrm{III} & \mathcal W_{1,t} + \mathcal W_{2,t} - \lambda I & b_{1,t} + b_{2,t} \\
\mathrm{IV}  & \mathcal W_{2,t}\mathcal W_{1,t} & \mathcal W_{2,t} b_{1,t} + b_{2,t}
\end{array}.
\end{equation}
Approximating the \emph{same} continuous trajectory therefore requires matching $(\mathcal L_t, c_t)$ across schemes in addition to fixing $\alpha_t$ and $\psi$. In particular, Scheme~III adds two affine terms, whereas Scheme~IV composes them, requiring a factorization within the chosen operator class. Without coefficient matching, the four schemes still belong to the common model class~\eqref{eq:sep-flow} while discretizing distinct instances of it.

\section{Four Semi-Implicit Operator-Splitting Schemes}
\label{sec:splitting-schemes}

Building on the resolvent relation~\eqref{eq:implicit-relation}, this section derives the discrete substeps and explicit layer-to-layer maps for four architectures of increasing structural richness: plain feedforward (Scheme~I), weighted residual (Scheme~II), six-step two-operator residual (Scheme~III), and post-activation residual (Scheme~IV). Throughout, $h = T/L$ and all time-dependent coefficients are frozen at $t_\ell = \ell h$ (writing $\mathcal W_j^\ell = \mathcal W_{j, t_\ell}$ and $b_j^\ell = b_{j, t_\ell}$). Fractional superscripts on $z$ index intermediate numerical stages within a full time step rather than intermediate physical times.

\subsection{Scheme I: Semi-Implicit Splitting (Plain Feedforward)}

We begin with the sequential semi-implicit splitting of \citet{chen2026neural}, which applies an explicit affine step followed by an implicit nonlinear step. This construction shows directly how a plain feedforward layer arises without an external skip connection.

\paragraph{Continuous equation.}
We begin with the separation-structured flow
\begin{equation}
\frac{dz}{dt} = \mathcal W_t z + b_t + \alpha_t \psi(z).
\end{equation}

\paragraph{Discrete splitting.}
For $\ell = 0, \ldots, L-1$, a Lie (sequential) splitting~\cite[Section~2.2]{Glowinski2016} applies an explicit affine substep followed by an implicit nonlinear substep:
\begin{equation}\label{eq:stagesI}
\begin{cases}
\dfrac{z^{\ell+\frac12} - z^\ell}{h} = \mathcal W^\ell z^\ell + b^\ell, \\[6pt]
\dfrac{z^{\ell+1} - z^{\ell+\frac12}}{h} = \alpha^\ell \psi(z^{\ell+1}).
\end{cases}
\end{equation}

\paragraph{Derivation and layer map.}
The explicit stage gives $z^{\ell+\frac12} = (I + h \mathcal W^\ell) z^\ell + h b^\ell$. Rearranging the second equation yields $z^{\ell+1} - h \alpha^\ell \psi(z^{\ell+1}) = z^{\ell+\frac12}$, whose unique solution is $z^{\ell+1} = \sigma_h^\ell(z^{\ell+\frac12})$. Eliminating the intermediate state yields the layer mapping
\begin{equation}\label{eq:layerI}
\boxed{z^{\ell+1} = \sigma_h^\ell\bigl((I + h \mathcal W^\ell) z^\ell + h b^\ell\bigr).}
\end{equation}
At fixed resolution,~\eqref{eq:layerI} has the algebraic form of a \emph{plain feedforward layer} with effective affine weight $I + h \mathcal W^\ell$ and bias $h b^\ell$, though parameterizing $\mathcal W^\ell$ explicitly induces a different initialization and optimization geometry from an unconstrained affine layer.

\subsection{Scheme II: Weighted Residual Splitting with Linear Decay}

To introduce an explicit skip pathway alongside the activated branch, we apply parallel splitting with branch averaging~\cite[Section~2.8]{lu1992parallel,Glowinski2016}. We also allow an optional step-size-independent linear decay term $-\lambda z$ ($\lambda \ge 0$) in the continuous flow, which is treated implicitly on the skip branch and reduces to an undamped identity skip when $\lambda = 0$. The resulting update takes the form of a weighted residual layer.

\paragraph{Continuous equation.}
Including an optional step-size-independent linear decay parameter $\lambda \ge 0$ (absorbed into $\mathcal L_t = \mathcal W_t - \lambda I$ in~\eqref{eq:sep-flow}), consider
\begin{equation}
\frac{dz}{dt} = -\lambda z + \mathcal W_t z + b_t + \alpha_t \psi(z).
\end{equation}
At the continuous level, separating out $-\lambda z$ explicitly introduces linear damping (contributing $-\lambda \|z\|^2 \le 0$ to the energy balance), a natural stabilization mechanism in controlled evolution equations that counteracts unbounded latent-state growth driven by $\mathcal W_t z + b_t$. Treating this damping term implicitly on its own parallel branch preserves unconditional contractivity $(1 + 2\lambda h)^{-1} \le 1$ for any step size while reducing smoothly to the undamped flow when $\lambda = 0$.

\paragraph{Discrete splitting.}
For $\ell = 0, \ldots, L-1$, an additive (parallel) splitting~\cite[Section~2.8]{lu1992parallel,Glowinski2016} averages two branches of step $2h$ to form one full time step of size $h$:
\begin{equation}\label{eq:stagesII}
\begin{cases}
\dfrac{z^{\ell+\frac13} - z^\ell}{2h} = \mathcal W^\ell z^\ell + b^\ell + \alpha^\ell \psi(z^{\ell+\frac13}), \\[6pt]
\dfrac{z^{\ell+\frac23} - z^\ell}{2h} = -\lambda z^{\ell+\frac23}, \\[6pt]
z^{\ell+1} = \dfrac12\bigl(z^{\ell+\frac13} + z^{\ell+\frac23}\bigr).
\end{cases}
\end{equation}

\paragraph{Derivation and layer map.}
The decay branch solves directly to $z^{\ell+\frac23} = z^\ell / (1 + 2\lambda h)$. Rewriting the first equation as $z^{\ell+\frac13} - 2h \alpha^\ell \psi(z^{\ell+\frac13}) = (I + 2h \mathcal W^\ell) z^\ell + 2h b^\ell$ gives $z^{\ell+\frac13} = \sigma_{2h}^\ell((I + 2h \mathcal W^\ell) z^\ell + 2h b^\ell)$. Averaging both branches produces
\begin{equation}\label{eq:layerII}
\boxed{
z^{\ell+1} = \frac{z^\ell}{2(1 + 2\lambda h)}
+ \frac12 \sigma_{2h}^\ell\bigl((I + 2h \mathcal W^\ell) z^\ell + 2h b^\ell\bigr).
}
\end{equation}
Equation~\eqref{eq:layerII} defines a \emph{weighted residual layer}. Both branches receive the current feature state $z^\ell$. The skip branch transmits a copy of the input scaled by linear damping, and the other branch applies a trainable affine map followed by the resolvent activation. The layer averages the two branch outputs. When $\lambda=0$, it gives equal weight to the original features and the activated features. When $\lambda>0$, it reduces the weight on the original features to $[2(1+2\lambda h)]^{-1}$.

The contribution of Scheme~II is the derivation of this weighted residual update from the separation-structured flow via parallel splitting. Branch averaging creates the explicit skip pathway even at $\lambda = 0$, whereas a positive decay rate $\lambda > 0$ optionally damps the skip coefficient to $[2(1 + 2\lambda h)]^{-1}$, and the branch step size $2h$ sets the activation scale. The factor of two compensates for averaging, so to first order each branch contributes $h$ times its part of the continuous vector field. By contrast, although the commonly used single-operator explicit residual block $z^{\ell+1} = z^\ell + \sigma(\mathcal W^\ell z^\ell + b^\ell)$ can also be written formally as an explicit two-stage discretization of~\eqref{eq:1}, its local truncation error fails to vanish as $h \to 0$ (see Appendix~\ref{app:inconsistent-resnet}); consistent residual discretizations of~\eqref{eq:1} therefore require parallel splitting as in Schemes~II--III or composite semi-implicit splitting as in Scheme~IV.

\subsection{Scheme III: Six-Step Splitting (Two-Operator Residual Module)}

Many deep residual architectures stack two linear transformations separated by an internal activation before adding the skip connection. We next show how splitting the affine term additively into two operators and applying implicit stages both internally and after branch averaging produces such a two-operator residual module.

\paragraph{Continuous equation.}
Splitting the affine term into two additive linear operators $\mathcal W_{1,t}, \mathcal W_{2,t}$ on $\RR^d$ (specializing to spatial convolutions in convolutional residual blocks) with biases $b_{1,t}, b_{2,t}$ and optional linear decay $\lambda \ge 0$ gives
\begin{equation}
\frac{dz}{dt} = -\lambda z + (\mathcal W_{1,t} + \mathcal W_{2,t}) z + b_{1,t} + b_{2,t} + \alpha_t \psi(z).
\end{equation}

\paragraph{Discrete splitting.}
Methodologically, we construct a hybrid sequential--parallel splitting that combines sequential Lie splitting~\cite[Section~2.2]{Glowinski2016} with parallel splitting-up and branch averaging~\cite{lu1992parallel} and~\citet[Section~2.8]{Glowinski2016}, following the hybrid operator-splitting paradigm used to derive structured neural architectures in~\citet{tai2024pottsmgnet,tai2025mathematical}. Partitioning the right-hand side as $\bigl[-\lambda z + (\mathcal W_{1,t} z + b_{1,t}) + \tfrac13 \alpha_t \psi(z) + (\mathcal W_{2,t} z + b_{2,t})\bigr] + \tfrac23 \alpha_t \psi(z)$, an outer sequential step separates a parallel-split block (whose transformed branch executes a three-stage Lie splitting over branch step $2h$) from a post-merge implicit nonlinear substep over step $h$. Each full time step consists of six substeps:
\begin{equation}\label{eq:stagesIII}
\begin{cases}
\dfrac{z^{\ell+\frac16} - z^\ell}{2h} = \mathcal W_1^\ell z^\ell + b_1^\ell, \\[6pt]
\dfrac{z^{\ell+\frac13} - z^{\ell+\frac16}}{2h} = \dfrac13 \alpha^\ell \psi(z^{\ell+\frac13}), \\[6pt]
\dfrac{z^{\ell+\frac12} - z^{\ell+\frac13}}{2h} = \mathcal W_2^\ell z^{\ell+\frac13} + b_2^\ell, \\[6pt]
\dfrac{z^{\ell+\frac23} - z^\ell}{2h} = -\lambda z^{\ell+\frac23}, \\[6pt]
z^{\ell+\frac56} = \dfrac12\bigl(z^{\ell+\frac23} + z^{\ell+\frac12}\bigr), \\[6pt]
\dfrac{z^{\ell+1} - z^{\ell+\frac56}}{h} = \dfrac23 \alpha^\ell \psi(z^{\ell+1}).
\end{cases}
\end{equation}

\paragraph{Derivation and layer map.}
Both implicit substeps share the same effective scale $2h/3$ (arising from $(2h)(1/3) = 2h/3$ in the transformed branch and $(h)(2/3) = 2h/3$ after branch averaging), yielding sequentially
\begin{align*}
z^{\ell+\frac13} &= \sigma_{2h/3}^\ell\bigl((I + 2h \mathcal W_1^\ell) z^\ell + 2h b_1^\ell\bigr), \\
z^{\ell+\frac12} &= (I + 2h \mathcal W_2^\ell) z^{\ell+\frac13} + 2h b_2^\ell, \\
z^{\ell+\frac23} &= \frac{z^\ell}{1 + 2\lambda h},
\qquad z^{\ell+1} = \sigma_{2h/3}^\ell\Bigl(\frac12\bigl(z^{\ell+\frac23} + z^{\ell+\frac12}\bigr)\Bigr).
\end{align*}
Substituting these intermediate states gives the complete update
\begin{equation}\label{eq:layerIII}
\boxed{\begin{aligned}
z^{\ell+1} = \sigma_{2h/3}^\ell\Bigl(&\frac{z^\ell}{2(1 + 2\lambda h)} + h b_2^\ell \\
&+ \frac12 (I + 2h \mathcal W_2^\ell)\,\sigma_{2h/3}^\ell\bigl((I + 2h \mathcal W_1^\ell) z^\ell + 2h b_1^\ell\bigr)\Bigr).
\end{aligned}}
\end{equation}
Equation~\eqref{eq:layerIII} defines a \emph{two-operator residual module}. The transformed branch applies two trainable affine updates with a resolvent activation between them. The skip branch carries a damped copy of the input. The module averages the two branch outputs and applies a second resolvent to the combined state. Averaging also scales the second bias from $2h b_2^\ell$ in the transformed branch to $h b_2^\ell$ in the combined state. When the two linear operators are convolutions, this gives a two-convolution residual block with activations between the convolutions and after the branch merge.

The contribution of Scheme~III is to derive this arrangement of affine updates, skip connection, and activations from the additive split of the separation-structured flow. To first order, averaging halves the contribution of the internal activation, and the outer activation contributes at its full stage scale. Using $2h/3$ for both stages therefore gives nonlinear increments of $h/3$ and $2h/3$ times the nonlinear vector field, together matching the nonlinear increment over one time step $h$.

\subsection{Scheme IV: Two-Operator Residual Splitting with Post-Addition Activation}

Rather than decomposing the linear operator as a sum as in Scheme~III, we now factorize the affine term by composition. Treating the nonlinear term implicitly after the first affine map and again after residual addition recovers the original post-activation ResNet block of~\citet{he2016deep}, which predates the pre-activation variant~\cite{he2016preact} with an unactivated outer skip that is commonly assumed in neural ODE models.

\paragraph{Continuous equation.}
Factorizing the affine term by composition rather than addition yields
\begin{equation}
\frac{dz}{dt} = \mathcal W_{2,t}(\mathcal W_{1,t} z + b_{1,t}) + b_{2,t} + \alpha_t \psi(z),
\end{equation}
whose effective linear operator is $\mathcal W_{2,t} \mathcal W_{1,t}$ and effective bias is $\mathcal W_{2,t} b_{1,t} + b_{2,t}$.

\paragraph{Discrete splitting.}
For $\ell = 0, \ldots, L-1$, two implicit stages of scale $h$ are applied:
\begin{equation}\label{eq:stagesIV}
\begin{cases}
z^{\ell+\frac12} = \mathcal W_1^\ell z^\ell + b_1^\ell + h \alpha^\ell \psi(z^{\ell+\frac12}), \\[6pt]
z^{\ell+1} = z^\ell + h\bigl(\mathcal W_2^\ell z^{\ell+\frac12} + b_2^\ell\bigr) + h \alpha^\ell \psi(z^{\ell+1}).
\end{cases}
\end{equation}

\paragraph{Derivation and layer map.}
Solving both implicit stages via $\sigma_h^\ell$ gives $z^{\ell+\frac12} = \sigma_h^\ell(\mathcal W_1^\ell z^\ell + b_1^\ell)$ and
\begin{equation}\label{eq:layerIV}
\boxed{z^{\ell+1} = \sigma_h^\ell\!\left(z^\ell + h \mathcal W_2^\ell\,\sigma_h^\ell(\mathcal W_1^\ell z^\ell + b_1^\ell) + h b_2^\ell\right).}
\end{equation}
This recovers the classical \emph{post-activation residual block} of~\citet{he2016deep}, with one activation after the first affine map and a second after residual addition. Whereas standard explicit ODE discretizations place an unactivated identity skip outside the nonlinearity and lose even zero-order consistency if wrapped by a fixed outer activation, identifying both nonlinear stages with the step-scaled resolvent $\sigma_h^\ell$ yields, to the best of our knowledge, the first consistent time discretization of a continuous differential equation that directly produces this original post-activation ResNet architecture. At a fixed resolution, $h$ can be absorbed into $\mathcal W_2^\ell$ and $b_2^\ell$, while both activations remain step-size dependent under depth refinement.

\section{Convergence Analysis for the Four Splitting Schemes}
\label{sec:convergence}

The formulas in Section~\ref{sec:splitting-schemes} identify the architectures at a given depth. The convergence question is whether their layer states follow the intended continuous trajectory as we increase the depth $L$ and reduce the time step $h = T/L$, keeping the continuous coefficients, initial state, and horizon $T$ fixed. This requires checking that each full layer advances the intended vector field and controlling the propagation of the error made at each step.

\subsection{Assumptions and Resolvent Estimates}
\label{sec:conv-resolvent}

An implicit activation defines a layer update through a nonlinear equation. Its solution must be unique for every stage input, and its dependence on that input controls how errors propagate through the layer. The following assumptions also give the time regularity needed to compare a discrete step with the exact trajectory.

\begin{assumption}\label{ass:global}
We assume that the nonlinearity $\psi : \RR^d \to \RR^d$ is globally Lipschitz with constant $L_\psi$ and dissipative:
\begin{equation}\label{eq:dissipative}
\langle \psi(x) - \psi(y), x - y \rangle \le 0, \qquad x, y \in \RR^d.
\end{equation}
All affine coefficients of the scheme and $\alpha_t$ are bounded and Lipschitz continuous in time on $[0, T]$, with $0 \le \alpha_t \le \overline\alpha$. The parameter $\lambda \ge 0$, the continuous coefficients, $\psi$, and the initial state $z(0)$ are independent of $h$.
\end{assumption}

Linear growth $\|\psi(z)\| \le \|\psi(0)\| + L_\psi \|z\|$ ensures that each continuous equation has a unique bounded solution on $[0, T]$. Choose $h_0 \le 1$ such that $2 h_0 \overline\alpha L_\psi < 1$ (this restriction is vacuous if $\overline\alpha L_\psi = 0$). Nonexpansiveness in the lemma below bounds the gain of the activation by one. Its expansion identifies the first-order nonlinear increment supplied by the activation at each stage scale.

\begin{lemma}\label{lem:resolvent}
Under Assumption~\ref{ass:global}, for every $0 \le \gamma \le 2h_0$, the activation $\sigma_\gamma^\ell = (I - \gamma \alpha^\ell \psi)^{-1}$ is well defined on $\RR^d$ and satisfies
\begin{align}
\|\sigma_\gamma^\ell(x) - \sigma_\gamma^\ell(y)\| &\le \|x - y\|, \label{eq:nonexpansive}\\
\|\sigma_\gamma^\ell(x) - x\| &\le \gamma \alpha^\ell \|\psi(x)\|. \label{eq:resolventincrement}
\end{align}
Moreover, for each fixed $\theta \in \{1, 2, 2/3\}$,
\begin{equation}\label{eq:sigmaexpansion}
\sigma_{\theta h}^\ell(x) = x + \theta h \alpha^\ell \psi(x) + O(h^2),
\end{equation}
uniformly for $x$ in bounded sets and uniformly in $\ell$.
\end{lemma}
\begin{proof}
For any fixed $x \in \RR^d$, the map $u \mapsto x + \gamma \alpha^\ell \psi(u)$ is a contraction with factor $\gamma \overline\alpha L_\psi < 1$, so it has a unique fixed point. Subtracting~\eqref{eq:implicit-eq} for outputs $u = \sigma_\gamma^\ell(x)$ and $v = \sigma_\gamma^\ell(y)$ and applying dissipativity~\eqref{eq:dissipative} gives
\[
\|u - v\|^2 \le \langle x - y, u - v \rangle \le \|x - y\|\,\|u - v\|,
\]
establishing~\eqref{eq:nonexpansive}. Since $\sigma_\gamma^\ell(x - \gamma \alpha^\ell \psi(x)) = x$, applying~\eqref{eq:nonexpansive} immediately yields~\eqref{eq:resolventincrement}. For $u = \sigma_{\theta h}^\ell(x)$,~\eqref{eq:resolventincrement} gives $u - x = O(h)$ on bounded sets, and~\eqref{eq:implicit-eq} then implies
\[
\|u - x - \theta h \alpha^\ell \psi(x)\| \le \theta h \overline\alpha L_\psi \|u - x\| = O(h^2),
\]
proving~\eqref{eq:sigmaexpansion} without requiring differentiability of $\psi$.
\end{proof}

\begin{remark}
Because $-\psi$ is continuous and monotone on $\RR^d$, Minty's theorem guarantees that $(I - \gamma \alpha^\ell \psi)^{-1}$ actually exists uniquely on $\RR^d$ for \emph{every} $\gamma \ge 0$~\cite{bauschke2017convex}. Imposing $2h_0 \overline\alpha L_\psi < 1$ above simply allows a self-contained contraction proof without invoking maximal monotonicity theory.
\end{remark}

\subsection{Consistency and Stability of the Layer Maps}
\label{sec:conv-onestep}

Let $\Phi_{\ell, h}^s$ denote the complete layer map of scheme $s \in \{\mathrm{I}, \mathrm{II}, \mathrm{III}, \mathrm{IV}\}$ and $f_s(t, z)$ its continuous right-hand side from Section~\ref{sec:splitting-schemes}. The coefficient of $h$ in the full layer update identifies the vector field that the layer advances. The calculation accounts for all affine updates, skip weights, and implicit stages, including the attenuation of the inner activation by averaging in Scheme~III. The second estimate bounds the change in a layer output caused by a perturbation in its input. The constants in both estimates are uniform in $\ell$ and $h$.

\begin{proposition}\label{prop:one-step}
Under Assumption~\ref{ass:global}, each of Schemes~I--IV satisfies
\begin{equation}\label{eq:layerexpansion}
\Phi_{\ell, h}^s(z) = z + h f_s(t_\ell, z) + O(h^2)
\end{equation}
uniformly on every fixed bounded set, and
\begin{equation}\label{eq:layerstability}
\|\Phi_{\ell, h}^s(x) - \Phi_{\ell, h}^s(y)\| \le (1 + C h)\|x - y\| \qquad (x, y \in \RR^d)
\end{equation}
for all $0 < h \le h_0$ and a uniform constant $C > 0$.
\end{proposition}
\begin{proof}
To establish consistency, freeze all coefficients at $t = t_\ell$, write $\alpha = \alpha_{t_\ell}$, and evaluate at a bounded state $z$. By Lemma~\ref{lem:resolvent}, each implicit stage perturbs a bounded input by $O(h)$, and whenever $x = z + O(h)$, Lipschitz continuity gives $\psi(x) = \psi(z) + O(h)$.

\paragraph{Scheme I.}
With $g(z) = \mathcal W z + b$, the explicit stage is $z^{\ell+\frac12} = z + h g(z)$, so
\[
\Phi_{\ell, h}^{\mathrm{I}}(z) = \sigma_h^\ell(z + h g(z)) = z + h\bigl(g(z) + \alpha \psi(z)\bigr) + O(h^2).
\]

\paragraph{Scheme II.}
The two branches satisfy $z^{\ell+\frac13} = z + 2h(g(z) + \alpha \psi(z)) + O(h^2)$ and $z^{\ell+\frac23} = z - 2\lambda h z + O(h^2)$. Averaging gives
\[
\Phi_{\ell, h}^{\mathrm{II}}(z) = z + h\bigl(-\lambda z + g(z) + \alpha \psi(z)\bigr) + O(h^2).
\]

\paragraph{Scheme III.}
The first affine stage and internal activation yield
\[
z^{\ell+\frac13} = z + 2h(\mathcal W_1 z + b_1) + \tfrac23 h \alpha \psi(z) + O(h^2).
\]
Since $z^{\ell+\frac13} - z = O(h)$, the second affine stage satisfies
\[
z^{\ell+\frac12} = (I + 2h \mathcal W_2) z^{\ell+\frac13} + 2h b_2 = z + 2h\bigl((\mathcal W_1 + \mathcal W_2) z + b_1 + b_2\bigr) + \tfrac23 h \alpha \psi(z) + O(h^2).
\]
Averaging with $z^{\ell+\frac23} = z - 2\lambda h z + O(h^2)$ gives
\[
z^{\ell+\frac56} = z + h\bigl((\mathcal W_1 + \mathcal W_2 - \lambda I) z + b_1 + b_2 + \tfrac13 \alpha \psi(z)\bigr) + O(h^2).
\]
Applying the outer activation adds the remaining $2h \alpha \psi(z)/3 + O(h^2)$ (so the nonlinear weights sum as $1/3 + 2/3 = 1$), yielding
\[
\Phi_{\ell, h}^{\mathrm{III}}(z) = z + h\bigl((\mathcal W_1 + \mathcal W_2 - \lambda I) z + b_1 + b_2 + \alpha \psi(z)\bigr) + O(h^2).
\]

\paragraph{Scheme IV.}
Although $\mathcal W_1 z + b_1$ need not lie close to $z$, it remains bounded, so its implicit correction satisfies $z^{\ell+\frac12} = \mathcal W_1 z + b_1 + h \alpha \psi(\mathcal W_1 z + b_1) + O(h^2)$. Thus the input to the outer activation is
\[
x = z + h(\mathcal W_2 z^{\ell+\frac12} + b_2) = z + h\bigl(\mathcal W_2(\mathcal W_1 z + b_1) + b_2\bigr) + O(h^2),
\]
where the internal $O(h)$ nonlinear correction enters only at $O(h^2)$. Since $x - z = O(h)$, applying $\sigma_h^\ell$ gives
\[
\Phi_{\ell, h}^{\mathrm{IV}}(z) = z + h\bigl(\mathcal W_2(\mathcal W_1 z + b_1) + b_2 + \alpha \psi(z)\bigr) + O(h^2).
\]

\paragraph{Stability.}
Let $M_W$ bound the norms of all linear coefficients on $[0, T]$, and set $d_h = (1 + 2\lambda h)^{-1} \le 1$. Biases cancel in differences, and nonexpansiveness of every activation gives
\begin{align}
\Lip(\Phi_{\ell, h}^{\mathrm{I}}) &\le 1 + h M_W, \notag\\
\Lip(\Phi_{\ell, h}^{\mathrm{II}}) &\le \tfrac12(d_h + 1 + 2h M_W), \notag\\
\Lip(\Phi_{\ell, h}^{\mathrm{III}}) &\le \tfrac12\bigl(d_h + (1 + 2h M_W)^2\bigr), \notag\\
\Lip(\Phi_{\ell, h}^{\mathrm{IV}}) &\le 1 + h M_W^2. \label{eq:stabilitybounds}
\end{align}
For $0 < h \le h_0$, every right-hand side is bounded by $1 + C h$ with $C = 1 + \max\{M_W, 2 M_W + 2 h_0 M_W^2, M_W^2\}$ (where the additive $1$ guarantees $C > 0$ for the global bound below).
\end{proof}

\subsection{First-Order Convergence}
\label{sec:conv-global}

A layer started from the exact state makes a local error of order $h^2$. Each subsequent layer can amplify an existing error by at most $1+Ch$, so the total amplification over $L$ layers is at most $e^{CT}$. At fixed $T$, the accumulation of $L$ local errors of order $h^2$ gives a global error of order $h$.

\begin{theorem}\label{thm:convergence}
Under Assumption~\ref{ass:global}, let $z(t)$ solve the continuous equation associated with any one of Schemes~I--IV and let $z^0 = z(0)$. Then there exists a constant $C_T$, independent of $h$ and $L$, such that
\[
\max_{0 \le \ell \le L} \|z^\ell - z(t_\ell)\| \le C_T h,
\qquad h = T/L \le h_0.
\]
\end{theorem}
\begin{proof}
The exact trajectory is bounded and Lipschitz in time on $[0, T]$. On a bounded neighborhood of this trajectory, the time-Lipschitz coefficients and Lipschitz nonlinearity yield $\|f_s(t+r, z(t+r)) - f_s(t, z(t))\| \le C_f r$, so integration over $r \in [0, h]$ gives $z(t+h) = z(t) + h f_s(t, z(t)) + O(h^2)$ uniformly in $t$. Combining this with Proposition~\ref{prop:one-step}, the local truncation error
\begin{equation}\label{eq:tau}
\tau_{\ell+1}^s := \frac{\Phi_{\ell, h}^s(z(t_\ell)) - z(t_{\ell+1})}{h}
\end{equation}
obeys $\|\tau_{\ell+1}^s\| \le C_\tau h$ uniformly in $\ell$. Setting $e^\ell = z(t_\ell) - z^\ell$,~\eqref{eq:layerstability} and~\eqref{eq:tau} imply
\[
\|e^{\ell+1}\| = \|\Phi_{\ell, h}^s(z(t_\ell)) - \Phi_{\ell, h}^s(z^\ell) - h \tau_{\ell+1}^s\|
\le (1 + C h)\|e^\ell\| + C_\tau h^2.
\]
Iterating from $e^0 = 0$ gives
\[
\|e^n\| \le C_\tau h^2 \sum_{j=0}^{n-1} (1 + C h)^j \le \frac{C_\tau}{C}(e^{CT} - 1) h,
\qquad 0 \le n \le L.
\]
\end{proof}

Theorem~\ref{thm:convergence} bounds the error at every layer, including the terminal state used by the readout. In particular, $\|\mathcal R z^L - \mathcal R z(T)\| \le \|\mathcal R\| C_T T/L$. When two schemes use the same initial state and their effective affine and nonlinear terms agree, their latent trajectories approach one another at rate $O(h)$ on the common time grid. The theorem also bounds the discrete states by $\max_{t \in [0,T]} \|z(t)\| + C_T h_0$.

\section{Latent-State Sensitivity and Gradient Propagation}
\label{sec:jacobian}

Section~\ref{sec:convergence} bounds the error in the computed states. The derivative of the composed layer map describes how a perturbation of the initial latent state propagates forward and how a loss gradient propagates backward. We study this derivative under the same fixed-flow refinement $h = T/L$, with the additional regularity assumption
\begin{equation}\label{eq:smooth}
\psi \in C^1(\RR^d; \RR^d), \qquad \sup_{z \in \RR^d} \|D\psi(z)\| \le M_\psi.
\end{equation}
For a globally Lipschitz $C^1$ map one may take $M_\psi = L_\psi$. Denote the single-layer Jacobian by $J_\ell^s = D\Phi_{\ell, h}^s(z^\ell)$ and the full latent-state Jacobian by $J_{\mathrm{lat}} = J_{L-1}^s \cdots J_0^s$. The upper singular-value bound controls amplification of perturbations by this product. The lower bound controls their attenuation and depends on each layer derivative staying close to the identity.

\begin{theorem}\label{thm:jacobian}
Under Assumption~\ref{ass:global} and~\eqref{eq:smooth}, there exists a constant $K$, independent of $h$, $L$, and the state sequence, such that for all four schemes and $0 < h \le h_0$,
\begin{equation}\label{eq:layeridentity}
\|J_\ell^s - I\| \le K h, \qquad s \in \{\mathrm{I}, \mathrm{II}, \mathrm{III}, \mathrm{IV}\}.
\end{equation}
If in addition $K h \le 1/2$, then for every $v \in \RR^d$,
\begin{equation}\label{eq:twosided}
e^{-2KT}\|v\| \le \|J_{\mathrm{lat}} v\| \le e^{KT}\|v\|.
\end{equation}
The same bounds hold for $J_{\mathrm{lat}}^{\mathsf T}$, and
\begin{equation}\label{eq:identitydistance}
\|J_{\mathrm{lat}} - I\| \le e^{KT} - 1.
\end{equation}
\end{theorem}

Appendix~\ref{app:jacobian-proofs} shows how the resolvent derivative and the affine and skip paths of each scheme yield the single-layer estimate. It also explains how the product of these estimates controls sensitivity over depth.

For an initial latent perturbation $v$, the linearized terminal perturbation $J_{\mathrm{lat}}v$ has norm between $e^{-2KT}\|v\|$ and $e^{KT}\|v\|$. For a differentiable scalar loss, the same factors bound the norm of the backpropagated gradient $g_0 = J_{\mathrm{lat}}^{\mathsf T} g_L$ relative to the terminal gradient $g_L$. These factors depend on the coefficient bounds and total horizon $T$, independently of how many layers resolve that horizon. The distance of the full Jacobian from the identity is small when $KT$ is small, as quantified by~\eqref{eq:identitydistance}. For the full lifting--flow--readout architecture,
\begin{equation}\label{eq:fulljac}
J_{\mathrm{net}} = \mathcal R J_{\mathrm{lat}} \mathcal P, \qquad \|J_{\mathrm{net}}\| \le \|\mathcal R\|\, e^{KT} \|\mathcal P\|.
\end{equation}
A lower bound for $J_{\mathrm{net}}$ also requires the lifting and readout to preserve the relevant directions. Sensitivity to trainable parameters involves derivatives of the layer maps with respect to those parameters, a separate quantity from the latent-state derivative bounded here.

Theorem~\ref{thm:jacobian} relies on both the step-size scaling $h = T/L$ and the step-dependent resolvent form of the activations. Under the same depth-refinement protocol, Appendix~\ref{app:skip-jacobian-comparison} compares Schemes~I--IV against step-scaled and unscaled residual blocks, classical post-activation ResNets with a fixed post-addition ReLU, and fixed-activation plain feedforward networks, demonstrating that fixed outer activations or the absence of step-size scaling can break both the $I + O(h)$ single-layer bound and the depth-independent singular-value bounds, whereas the step-dependent resolvent preserves them across feedforward, weighted residual, and post-activation residual layers.

\section{Numerical Experiments}
\label{sec:numerics}

Our numerical study serves two complementary purposes. First, Section~\ref{sec:jacobian-experiment} directly tests the full-depth singular-value stability and single-layer $O(h)$ Jacobian scaling of Theorem~\ref{thm:jacobian} under controlled depth refinement ($T = 0.1$, $h = T/L$) against ordinary fixed-activation baselines. Second, Sections~\ref{sec:pde-1d}--\ref{sec:mhd} evaluate fixed-resolution neural networks trained end-to-end on one-dimensional PDE prediction and two-dimensional autoregressive fluid benchmarks, examining how update structure and resolvent-inspired activations shape single-step accuracy and multi-step rollout stability.

\FloatBarrier
\subsection{Experimental Overview and Protocol}
\label{sec:experimental-settings}

Table~\ref{tab:protocol-overview} summarizes the prediction tasks, training budgets, random seeds, and evaluation metrics. Because the trained predictors operate at fixed depth with independently learned weights rather than refining a fixed continuous flow, they probe architectural and activation behavior in practical training rather than testing the $h \to 0$ convergence theorem directly.

\begin{table}[htbp]
\caption{Overview of PDE prediction benchmarks, training budgets, seeds, and evaluation protocols. Abbreviations: NS, Navier--Stokes; MHD, magnetohydrodynamics; MgNO, multigrid neural operator; SD, sample standard deviation.}
\label{tab:protocol-overview}
\centering
\begin{tabular}{@{}>{\raggedright\arraybackslash}p{2.6cm}r>{\raggedright\arraybackslash}p{2.1cm}>{\raggedright\arraybackslash}p{6.6cm}@{}}\toprule
Task & Epochs & Seeds & Primary metric \\\midrule
Burgers / advection & 6000 & 0, 1, 2 & Best validation relative $L^2$ within run (mean $\pm$ SD) \\
Periodic NS & 300 & 33, 44, 55 & Ten-step validation $E_{10}$ averaged over epochs 280--300 \\
MHD (MgNO) & 300 & 33, 44, 55 & Twenty-step test $E_{20}$ at epoch 300 (mean $\pm$ SD) \\
MHD (external) & 300 & 33 & Twenty-step test $E_{20}$ at epoch 300 \\
\bottomrule\end{tabular}
\end{table}

Two resolvent-derived activations are contrasted with standard baselines:
\begin{itemize}
    \item \textbf{LogProx} (1D PDEs): the positive solution of $u + c \log u = x$, corresponding to the logarithmic resolvent of Appendix~\ref{app:log-convergence}, compared against ReLU~\cite{nair2010relu}.
    \item \textbf{PL-prox} (NS and MHD): the fixed piecewise-linear activation
    \begin{equation}\label{eq:pl-prox}
    \sigma_{\mathrm{PL}}(x) = \max(x, 0) + \tfrac17 \min(x, 0),
    \end{equation}
    which is the unit-scale resolvent $(I - \psi)^{-1}$ of the dissipative piecewise-linear map $\psi(x) = -6\min(x, 0)$, compared against GELU~\cite{hendrycks2016gelu}.
\end{itemize}
Across the benchmarks, \emph{PlainNet} denotes the plain feedforward hidden update $z^+ = \sigma(\mathcal F_j(z))$ without an internal skip connection (a plain convolutional baseline in 1D and the original MgNO hidden update in 2D), \emph{ResNet} denotes the single-operator residual control $z^+ = z + \sigma(\mathcal F_j(z))$, and \emph{PreAct ResNet} denotes the two-operator pre-activation residual control~\cite{he2016preact}. In the fixed-resolution experiments, Scheme~IV absorbs the step factor $h$ into its second operator, and Scheme~II within the multigrid neural operator (MgNO) backbone~\cite{he2024mgno} uses absorbed operator scales with zero decay ($\lambda = 0$).

For autoregressive prediction over horizon $H$, we report the horizon-averaged relative $L^2$ error
\begin{equation}\label{eq:rollout-error}
E_H = \frac{1}{H} \sum_{k=1}^H \operatorname{mean}_j \frac{\|\widehat u_{j,k} - u_{j,k}\|_2}{\|u_{j,k}\|_2},
\qquad H = 10\ \text{(NS)}, \quad H = 20\ \text{(MHD)},
\end{equation}
where $\|\cdot\|_2$ is the discrete spatial $\ell_2$ norm (over all seven channels jointly in MHD, averaging planes and rollout origins within each trajectory before weighting the ten physical conditions equally). Relative errors are rounded to four decimal places (or scientific notation for step-refinement diagnostics), while reported percentage changes are computed from full-precision values. Complete architectural, dataset, and optimization specifications are collected in Appendix~\ref{app:experiment-details}.

\FloatBarrier
\subsection{Depth- and Step-Refinement Verification of Latent-State Jacobians}
\label{sec:jacobian-experiment}

To test the depth-independent singular-value bounds~\eqref{eq:twosided} and single-layer scaling~\eqref{eq:layeridentity} independently of network training, we evaluate the composed latent-state Jacobian $J_{\mathrm{lat}} = J_{L-1} \cdots J_0$ along forward trajectories across increasing depths $L \in \{2, 8, 32, 128, 512\}$. For Schemes~I--IV, we fix total horizon $T = 0.1$, set $h = T/L$ and $\lambda = 0$, and choose the smooth, globally Lipschitz dissipative map $\psi(z) = -6\tanh z$ with $\alpha = 1$ ($\|D\psi\| \le 6$), implementing the exact stage structures of Section~\ref{sec:splitting-schemes} (including scale $2h/3$ at both implicit stages of Scheme~III). As ordinary unscaled baselines evaluated on the identical operators and initial states, we compare against standard PlainNet with fixed GELU, $z^+ = \operatorname{GELU}(\mathcal W_1 z + b_1)$, and standard two-operator ResNet with fixed GELU, $z^+ = z + \mathcal W_2 \operatorname{GELU}(\mathcal W_1 z + b_1) + b_2$.

In dimension $d = 16$, we draw affine operators across seeds 33, 44, and 55, normalize each linear factor to unit spectral norm, and evaluate six initial states per seed (18 operator--state pairs in total). Using the analytic chain-rule expressions of Appendix~\ref{app:jacobian-proofs} and double-precision singular-value decomposition, Table~\ref{tab:jacobian-smooth} reports the 18-sample median spectral norm $\|J_{\mathrm{lat}}\|$ across depths $L \in \{2, 8, 32, 128, 512\}$, together with the median smallest singular value $\sigma_{\min}(J_{\mathrm{lat}})$ at $L = 512$.

\begin{table}[htbp]
\caption{Full-depth Jacobian evolution across depths $L \in \{2, 8, 32, 128, 512\}$ (18 operator--state samples): median spectral norm $\|J_{\mathrm{lat}}\|$ and 512-layer median smallest singular value $\sigma_{\min}(J_{\mathrm{lat}})$. Schemes~I--IV refine $T = 0.1$ with $h = T/L$ ($\psi = -6\tanh$, $\alpha = 1$, $\lambda = 0$); PlainNet and ResNet use standard unscaled fixed-GELU updates.}
\label{tab:jacobian-smooth}
\centering
\small
\renewcommand{\arraystretch}{1.15}
\setlength{\tabcolsep}{2.5pt}
\begin{tabular*}{\linewidth}{@{\extracolsep{\fill}}lcccccc@{}}\toprule
 & \multicolumn{5}{c}{Spectral norm $\|J_{\mathrm{lat}}\|$} & $\sigma_{\min}(J_{\mathrm{lat}})$ \\
\cmidrule(lr){2-6}\cmidrule(l){7-7}
Model & \makebox[14mm][c]{$L = 2$} & $L = 8$ & $L = 32$ & $L = 128$ & $L = 512$ & $L = 512$ \\\midrule
Scheme I   & 0.9014 & 0.9140 & 0.9173 & 0.9181 & 0.9183 & 0.5402 \\
Scheme II  & 0.8671 & 0.9044 & 0.9149 & 0.9175 & 0.9182 & 0.5405 \\
Scheme III & 0.9175 & 0.9261 & 0.9285 & 0.9291 & 0.9292 & 0.5313 \\
Scheme IV  & 0.8913 & 0.9045 & 0.9080 & 0.9088 & 0.9090 & 0.5463 \\\midrule
PlainNet (GELU) & 0.2211 & $1.048\times 10^{-4}$ & $2.727\times 10^{-17}$ & $1.631\times 10^{-68}$ & $3.421\times 10^{-273}$ & $3.012\times 10^{-291}$ \\
ResNet (GELU)   & 1.5418 & 6.2510 & $5.813\times 10^{2}$ & $1.282\times 10^{12}$ & $1.856\times 10^{49}$ & $7.412\times 10^{29}$ \\
\bottomrule\end{tabular*}
\end{table}

Table~\ref{tab:jacobian-smooth} shows a stark contrast as depth grows. For Schemes~I--IV, $\|J_{\mathrm{lat}}\|$ converges smoothly and stabilizes around $0.91$--$0.93$ (with Schemes~I and~II approaching the same limit $\approx 0.918$, consistent with sharing the effective affine flow at $\lambda = 0$), while $\sigma_{\min}(J_{\mathrm{lat}})$ remains uniformly bounded near $0.53$--$0.55$ at 512 layers. By contrast, ordinary fixed-GELU PlainNet collapses exponentially to $3.421 \times 10^{-273}$ ($\sigma_{\min} = 3.012 \times 10^{-291}$), whereas unscaled fixed-GELU ResNet explodes exponentially to $1.856 \times 10^{49}$. Direct single-layer step-refinement verification from $h = 1/2$ down to $h = 2^{-14}$ is reported in Appendix~\ref{app:jacobian-experiment} (Tables~\ref{tab:jacobian-single-layer} and~\ref{tab:jacobian-controls}), confirming clean first-order convergence $\|D\Phi_h^s(z) - I\| = O(h)$ (observed orders $0.9990$--$0.9996$) for step-scaled resolvents versus deviations that stall at $O(1)$ values ($0.43$--$1.12$ at $h = 2^{-14}$) when the activation is replaced by fixed PL-prox or fixed GELU.

\FloatBarrier
\subsection{One-Dimensional PDEs: Burgers and Advection}
\label{sec:pde-1d}

Turning from synthetic step-refinement diagnostics to end-to-end trained PDE predictors, we first evaluate all derived schemes and baseline controls on two one-dimensional fixed-time PDE benchmarks under matched convolution budgets. Specifically, we predict the solution at physical time $0.5$ on the periodic domain $[0, 2\pi)$ for the viscous Burgers equation $u_t + u u_x = 0.1 u_{xx}$ and linear advection $u_t + u_x = 0$, discretized on 128 grid points. Each benchmark uses 204 training and 25 validation trajectories (out of 256 generated samples). All seven architectures (PlainNet, ResNet, PreAct ResNet, and Schemes~I--IV) share width 16 and six hidden circular convolutions (six single-operator or three two-operator blocks, approximately 4.8k parameters). Schemes~I--III apply pre-scaling batch normalization (BN)~\cite{ioffe2015bn} to the linear term prior to step-size scaling, $a\,\mathrm{BN}(\mathcal W z)$, while PlainNet, ResNet, and Scheme~IV use standard post-convolution BN, and PreAct ResNet uses pre-activation BN. Each model is trained for 6000 epochs with mean squared error (MSE) loss at learning rates $\eta \in \{0.001, 0.003\}$ across seeds 0, 1, and 2, comparing LogProx ($c = h$, with $h = 1/6$ or $1/3$) against ReLU. Tables~\ref{tab:pde-burgers} and~\ref{tab:pde-advection} summarize all 56 three-seed groups (168 runs).

\begin{table}[htbp]
\caption{Burgers equation: validation relative $L^2$ error ($\times 10^{-3}$), reported as mean $\pm$ SD of per-run best validation error over 6000 epochs (seeds 0, 1, 2). Bold denotes the lowest column mean.}
\label{tab:pde-burgers}
\centering
\setlength{\tabcolsep}{5pt}
\begin{tabular}{@{}lcccc@{}}\toprule
 & \multicolumn{2}{c}{LogProx} & \multicolumn{2}{c}{ReLU} \\
\cmidrule(lr){2-3}\cmidrule(l){4-5}
Model & $\eta = 0.001$ & $\eta = 0.003$ & $\eta = 0.001$ & $\eta = 0.003$ \\\midrule
PlainNet      & $13.80\pm1.09$ & $13.01\pm2.01$ & $18.12\pm0.26$ & $18.69\pm0.57$ \\
ResNet        & $9.49\pm3.57$  & $4.45\pm1.20$  & $18.22\pm5.23$ & $9.98\pm0.94$ \\
Scheme IV     & $8.45\pm2.96$  & $2.98\pm0.42$  & $17.30\pm1.37$ & $9.47\pm0.77$ \\
PreAct ResNet & $5.22\pm0.74$  & $\mathbf{2.29\pm0.46}$ & $14.91\pm1.75$ & $8.21\pm0.74$ \\
Scheme I      & $3.18\pm0.28$  & $2.78\pm0.41$  & $\mathbf{8.61\pm0.39}$ & $\mathbf{4.94\pm0.50}$ \\
Scheme II     & $\mathbf{2.87\pm0.21}$ & $2.46\pm0.25$ & $8.65\pm1.05$ & $5.68\pm0.08$ \\
Scheme III    & $3.88\pm0.74$  & $3.12\pm0.46$  & $11.74\pm0.31$ & $6.59\pm0.78$ \\
\bottomrule\end{tabular}
\end{table}

\begin{table}[htbp]
\caption{Advection equation: validation relative $L^2$ error ($\times 10^{-3}$), reported as mean $\pm$ SD of per-run best validation error over 6000 epochs (seeds 0, 1, 2). Bold denotes the lowest column mean.}
\label{tab:pde-advection}
\centering
\setlength{\tabcolsep}{5pt}
\begin{tabular}{@{}lcccc@{}}\toprule
 & \multicolumn{2}{c}{LogProx} & \multicolumn{2}{c}{ReLU} \\
\cmidrule(lr){2-3}\cmidrule(l){4-5}
Model & $\eta = 0.001$ & $\eta = 0.003$ & $\eta = 0.001$ & $\eta = 0.003$ \\\midrule
PlainNet      & $8.52\pm1.87$ & $8.73\pm0.68$ & $14.25\pm0.93$ & $11.78\pm0.67$ \\
ResNet        & $7.29\pm1.56$ & $4.37\pm1.20$ & $12.13\pm2.55$ & $10.38\pm1.38$ \\
Scheme IV     & $6.18\pm1.32$ & $3.15\pm0.25$ & $13.94\pm2.60$ & $8.19\pm1.23$ \\
PreAct ResNet & $5.11\pm0.28$ & $4.24\pm0.34$ & $17.65\pm1.44$ & $13.57\pm1.87$ \\
Scheme I      & $\mathbf{2.59\pm0.25}$ & $\mathbf{2.07\pm0.45}$ & $8.17\pm0.80$ & $\mathbf{4.49\pm0.21}$ \\
Scheme II     & $2.89\pm0.49$ & $2.34\pm0.57$ & $\mathbf{8.10\pm0.59}$ & $5.49\pm0.31$ \\
Scheme III    & $3.37\pm0.54$ & $2.22\pm0.37$ & $10.51\pm1.78$ & $5.92\pm0.04$ \\
\bottomrule\end{tabular}
\end{table}

\begin{figure}[htbp]
\centering
\includegraphics[width=\linewidth]{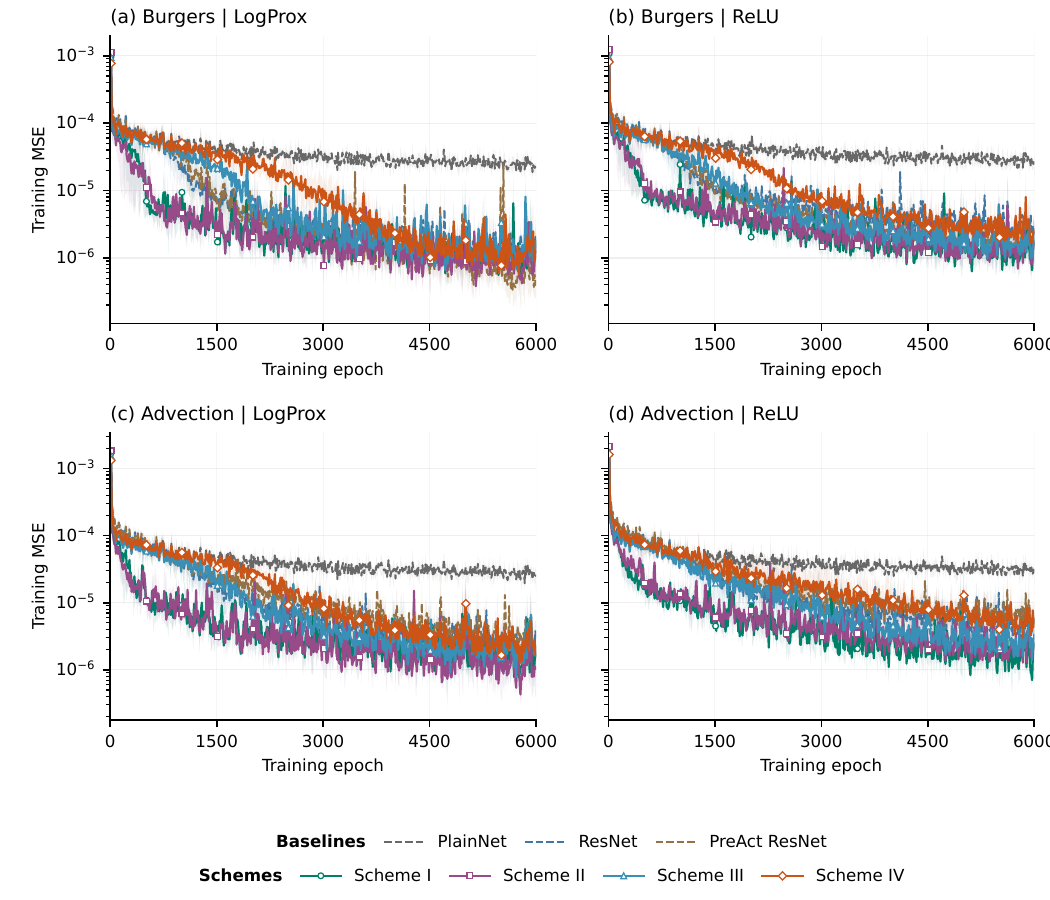}
\caption{Training MSE trajectories for Burgers (top) and advection (bottom) at $\eta = 0.003$ with LogProx (left) and ReLU (right). Shading spans the unsmoothed per-epoch seed minimum and maximum.}
\label{fig:pde-training}
\end{figure}

\begin{figure}[htbp]
\centering
\includegraphics[width=\linewidth]{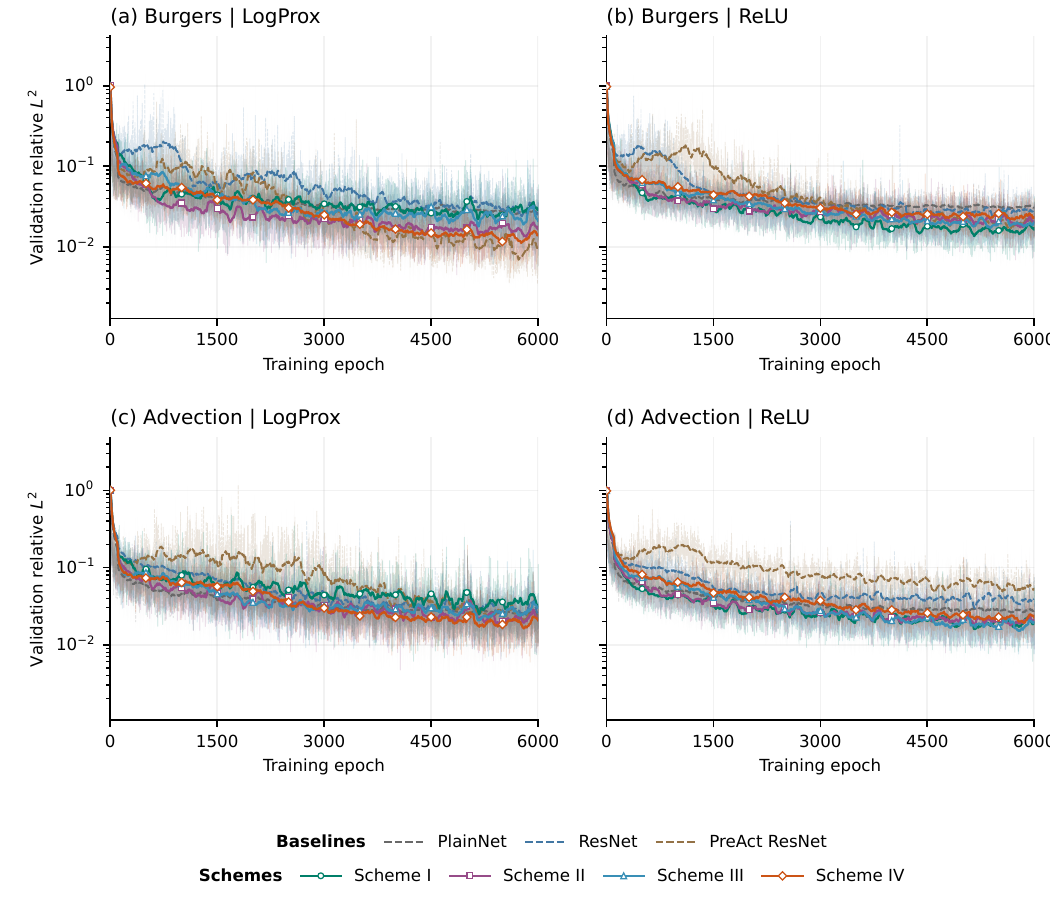}
\caption{Validation MSE trajectories for Burgers (top) and advection (bottom) at $\eta = 0.003$ with LogProx (left) and ReLU (right). Bold lines show a trailing 100-epoch arithmetic mean of these values, computed before log scaling. Shading spans the unsmoothed per-epoch seed minimum and maximum.}
\label{fig:pde-validation}
\end{figure}

Two clear patterns emerge from Tables~\ref{tab:pde-burgers} and~\ref{tab:pde-advection}. First, LogProx outperforms ReLU across every one of the 28 model--learning-rate--task pairs, often reducing validation error by a factor of two to three. Second, the best-performing update structure varies with both task and learning rate: Schemes~I and~II achieve the lowest means on seven of the eight panels (with Schemes~I and~II separated by less than one SD on low-rate ReLU advection, $8.17$ vs.\ $8.10 \times 10^{-3}$), whereas PreAct ResNet leads on Burgers with LogProx at $\eta = 0.003$ ($2.29 \times 10^{-3}$ vs.\ $2.46 \times 10^{-3}$ for Scheme~II). Figures~\ref{fig:pde-training} and~\ref{fig:pde-validation} display the corresponding training and validation MSE trajectories at $\eta = 0.003$, where Schemes~I and~II descend rapidly during early epochs while PlainNet plateaus an order of magnitude higher.


\FloatBarrier
\subsection{Periodic Navier--Stokes Rollouts}
\label{sec:ns}

Moving from fixed-time one-dimensional prediction to multi-step autoregressive dynamics, we next test how hidden-block structure and resolvent-inspired activations govern error accumulation on two-dimensional turbulent vorticity evolution. We evaluate ten-step autoregressive prediction on the public $64 \times 64$ periodic Navier--Stokes (NS) benchmark of~\citet{li2021fourier} at viscosity $10^{-5}$ (1000 training and 100 validation trajectories; 100 trajectories remain held out). All models share an identical MgNO backbone of width 32 with four hidden multigrid operators (2,883,300 parameters), differing only in hidden-block update, scaling/normalization layer, and activation (GELU vs.\ PL-prox); the scaling/normalization layer is either LayerNorm~\cite{ba2016layernorm} or a learnable spatially indexed affine transform, denoted Affine. As defined in Section~\ref{sec:experimental-settings}, \emph{PlainNet} corresponds to the original MgNO hidden update $\sigma(\mathcal F_j(z))$ without internal skip connections. Models are trained for 300 epochs with AdamW~\cite{loshchilov2019adamw} across seeds 33, 44, and 55 using a two-phase cosine schedule with a learning-rate restart after the 100th epoch (details in Appendix~\ref{app:experiment-details}).

\begin{table}[htbp]
\caption{Periodic NS ten-step validation error $E_{10}$ averaged over epochs 280--300 and seeds 33, 44, 55. Reduction is the mean per-seed percentage change from GELU to PL-prox; wins count seeds improved by PL-prox. Bold marks the lowest mean per activation.}
\label{tab:ns-main}
\centering
\begin{tabular}{@{}lrrrr@{}}\toprule
Architecture & GELU & PL-prox & Reduction & Wins \\\midrule
PlainNet + LayerNorm & 0.0565 & 0.0567 & $-0.44\%$ & 2/3 \\
PlainNet + Affine    & 0.0527 & 0.0508 & $3.32\%$  & 2/3 \\
ResNet + Affine      & 0.0582 & 0.0485 & $15.95\%$ & 3/3 \\
Scheme IV + Affine   & 0.0608 & \textbf{0.0475} & $21.26\%$ & 3/3 \\
Scheme II + Affine   & \textbf{0.0512} & 0.0499 & $2.34\%$  & 2/3 \\
\bottomrule\end{tabular}
\end{table}

Table~\ref{tab:ns-main} reveals a strong interaction between update structure and activation. Under GELU, Scheme~IV performs worst among the Affine models ($0.0608$) while Scheme~II leads ($0.0512$). Switching to PL-prox reverses this ordering across all three seeds: Scheme~IV drops by $21.26\%$ to the lowest overall error ($0.0475$), and ResNet improves by $15.95\%$ ($0.0582 \to 0.0485$), whereas Scheme~II improves modestly ($2.34\%$). A separate control at fixed Scheme~II and PL-prox (Appendix~\ref{app:ns-normalization}, Table~\ref{tab:ns-normalization}) confirms that replacing LayerNorm with Affine reduces error by $8.60\%$--$9.18\%$ on every seed.

\begin{table}[htbp]
\caption{NS horizon breakdown for Scheme~IV + Affine (validation relative $L^2$, aggregated as in Table~\ref{tab:ns-main}). Bold marks the lower error at each horizon.}
\label{tab:ns-horizons}
\centering
\begin{tabular}{@{}lrr@{}}\toprule
Activation & Step 1 & Step 10 \\\midrule
GELU    & \textbf{0.0091} & 0.2230 \\
PL-prox & 0.0123 & \textbf{0.1242} \\
\bottomrule\end{tabular}
\end{table}

\begin{figure}[htbp]
\centering
\includegraphics[width=\linewidth]{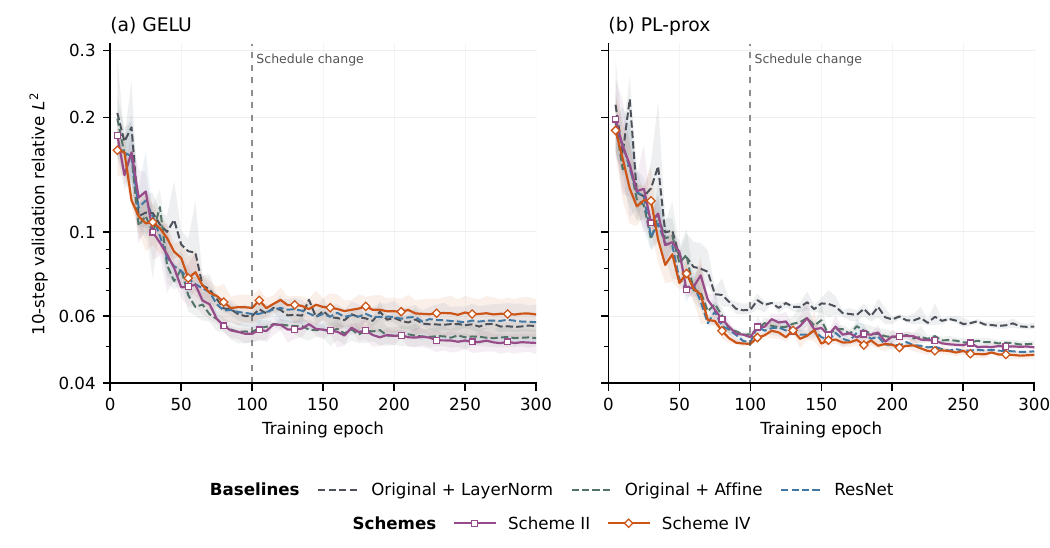}
\caption{Periodic NS ten-step validation relative $L^2$ error during training for GELU (left) and PL-prox (right). Lines show three-seed means (seeds 33, 44, 55) evaluated every five epochs; shaded bands denote pointwise min--max ranges. PlainNet curves (labeled ``Original'' in the legend, matching the original MgNO update) are shown with LayerNorm and Affine; ResNet and Schemes~II and~IV use Affine scaling; the dashed line marks the learning-rate restart after the 100th epoch.}
\label{fig:ns-learning}
\end{figure}

Decomposing the Scheme~IV rollout by forecast step (Table~\ref{tab:ns-horizons}) explains where the gain originates: PL-prox incurs a slightly higher one-step error ($0.0123$ vs.\ $0.0091$) yet cuts the tenth-step error nearly in half ($0.1242$ vs.\ $0.2230$). Immediate prediction accuracy is thus a poor proxy for autoregressive stability; consistent with the nonexpansive resolvent structure of~\eqref{eq:pl-prox}, the contractive slope ($1/7$) of PL-prox on negative inputs appears to curb error amplification under repeated composition. Figure~\ref{fig:ns-learning} shows the full validation curves across the two-phase learning-rate schedule.

\FloatBarrier
\subsection{Four-Plane MHD Rollouts and External Baselines}
\label{sec:mhd}

To stress-test the same update structures on a coupled multichannel system over a longer forecast horizon, we turn to twenty-step autoregressive prediction on the driven, compressible, isothermal turbulence benchmark \texttt{MHD\_64} from The Well~\cite{ohana2024well,well-mhd,cats}, preserving its official 77/10/10 trajectory split. From each $64^3$ trajectory we extract four $y$--$z$ planes ($x \in \{0, 16, 32, 48\}$) with seven physical fields (density, three velocity components, and three magnetic field components), rotating one plane per epoch during training and evaluating all four planes from three rollout origins per test trajectory.

\paragraph{Comparison within MgNO.}
All ten MgNO configurations share 2,907,684 parameters and are trained for 300 epochs with Adam~\cite{kingma2015adam} (cosine decay over epochs 1--100, constant rate $5 \times 10^{-6}$ over epochs 101--300) across seeds 33, 44, and 55. Table~\ref{tab:mhd-main} reports epoch-300 test performance (validation histories appear in Figure~\ref{fig:mhd-learning}, and epoch-100 vs.\ epoch-300 comparisons in Appendix~\ref{app:ns-normalization}, Table~\ref{tab:mhd-checkpoints}).

\begin{table}[htbp]
\caption{Four-plane MHD test errors at epoch 300 (seeds 33, 44, 55) in the seven-channel joint relative $L^2$ norm. $E_{20}$ is reported as mean $\pm$ SD; Step 1 and Step 20 show three-seed means. Bold marks the lowest mean per error column.}
\label{tab:mhd-main}
\centering
\setlength{\tabcolsep}{4pt}
\begin{tabular}{@{}llcrr@{}}\toprule
Architecture & Activation & $E_{20}$ & Step 1 & Step 20 \\\midrule
PlainNet + LayerNorm & GELU    & $0.8288\pm0.0399$ & 0.2504 & 1.3629 \\
PlainNet + LayerNorm & PL-prox & $0.6888\pm0.0047$ & \textbf{0.2276} & 0.8788 \\
PlainNet + Affine    & GELU    & $0.7922\pm0.0013$ & 0.3174 & 0.9337 \\
PlainNet + Affine    & PL-prox & $0.7921\pm0.0011$ & 0.3167 & 0.9334 \\
ResNet + Affine      & GELU    & $0.6604\pm0.0023$ & 0.2822 & 0.7758 \\
ResNet + Affine      & PL-prox & $0.6611\pm0.0028$ & 0.2833 & 0.7737 \\
Scheme IV + Affine   & GELU    & $0.6630\pm0.0066$ & 0.2763 & 0.7945 \\
Scheme IV + Affine   & PL-prox & $\mathbf{0.6586\pm0.0023}$ & 0.2829 & \textbf{0.7687} \\
Scheme II + Affine   & GELU    & $0.6662\pm0.0028$ & 0.2806 & 0.7970 \\
Scheme II + Affine   & PL-prox & $0.6587\pm0.0032$ & 0.2808 & 0.7734 \\
\bottomrule\end{tabular}
\end{table}

On MHD, residual update structure produces the largest gain: under Affine scaling, ResNet, Scheme~II, and Scheme~IV lower $E_{20}$ from $0.792$ (PlainNet) to $0.659$--$0.666$ across every seed and activation. Within the residual models, replacing GELU with PL-prox lowers $E_{20}$ on all three seeds for Scheme~II ($0.6662 \to 0.6587$, cutting Step-20 error from $0.7970$ to $0.7734$ with nearly unchanged Step-1 error) and on two of three seeds for Scheme~IV ($0.6630 \to 0.6586$). Overall, Scheme~IV/PL-prox ($0.6586 \pm 0.0023$) and Scheme~II/PL-prox ($0.6587 \pm 0.0032$) tie within one SD, and the leader flips across seeds. By contrast, PlainNet + LayerNorm + PL-prox achieves the lowest single-step error ($0.2276$) yet suffers substantial drift by Step~20 ($0.8788$), echoing the horizon trade-off observed on NS.

\begin{figure}[htbp]
\centering
\includegraphics[width=\linewidth]{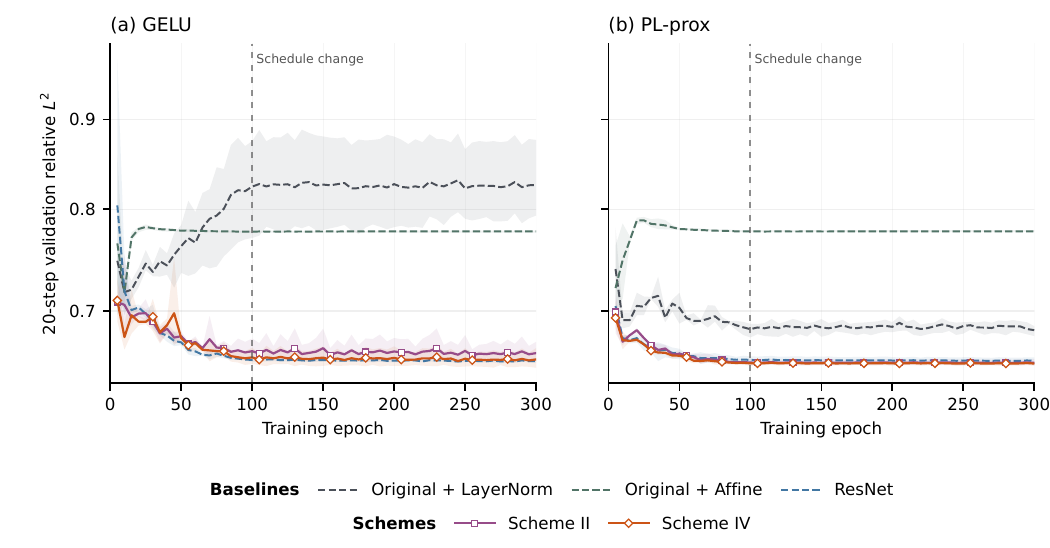}
\caption{Four-plane MHD twenty-step validation relative $L^2$ error during training for GELU (left) and PL-prox (right). Curves show three-seed means (seeds 33, 44, 55) evaluated every five epochs with pointwise min--max bands; as in Figure~\ref{fig:ns-learning}, PlainNet curves are labeled ``Original'' in the legend. The dashed line marks the epoch-100 switch to constant learning rate $5 \times 10^{-6}$.}
\label{fig:mhd-learning}
\end{figure}

\paragraph{Matched-budget comparison with Flowers and Walrus.}
To situate these MgNO variants against contemporary neural PDE architectures, we train small, from-scratch implementations of Flowers~\cite{muser2026flowers,flower-code} and Walrus~\cite{mccabe2025walrus,walrus-code} matched to approximately 2.9M parameters under the identical single-frame, four-plane, 300-epoch protocol on seed 33 (Table~\ref{tab:external-baselines}; architectural dimensions appear in Appendix~\ref{app:external-details}).

\begin{table}[htbp]
\caption{Matched-budget external baselines on four-plane MHD (seed 33, epoch 300, trained from scratch). Validation averages epochs 280--300; test columns use the epoch-300 checkpoint. Bold marks the lowest error per column.}
\label{tab:external-baselines}
\centering
\setlength{\tabcolsep}{4pt}
\begin{tabular}{@{}lrrrrr@{}}\toprule
Model & Parameters & Val.\ $E_{20}$ & Test $E_{20}$ & Step 1 & Step 20 \\\midrule
Scheme II + PL-prox & 2,907,684 & \textbf{0.6535} & \textbf{0.6574} & 0.2811 & \textbf{0.7710} \\
Scheme IV + PL-prox & 2,907,684 & 0.6544 & 0.6595 & 0.2829 & \textbf{0.7710} \\
Flowers             & 2,938,679 & 0.6580 & 0.6628 & \textbf{0.2040} & 0.8252 \\
Walrus              & 2,908,315 & 0.6750 & 0.6822 & 0.2570 & 0.8293 \\
\bottomrule\end{tabular}
\end{table}

On this single-seed benchmark, Scheme~II + PL-prox achieves the lowest twenty-step test error ($0.6574$), followed closely by Scheme~IV + PL-prox ($0.6595$, matching Scheme~II at Step~20 to four decimals, $0.7710$ vs.\ $0.7710$), Flowers ($0.6628$), and Walrus ($0.6822$). Both external baselines outperform the MgNO variants at Step~1 (especially Flowers at $0.2040$), yet accumulate substantially more error by Step~20 ($0.8252$ and $0.8293$), reinforcing the need to evaluate full rollout trajectories alongside one-step accuracy.

\FloatBarrier
\section{Discussion}
\label{sec:discussion}

We now reflect on the implications and boundaries of our theoretical and numerical results, focusing on three points: how dissipative resolvent activations relate to autoregressive stability, where our fixed-flow theorems meet the realities of end-to-end training, and what empirical and architectural extensions remain open.

\paragraph{Implicit activations and rollout stability.}
A recurring theme across both our theory and fluid experiments is the stabilizing role of dissipative resolvent activations. Analytically, dissipativity guarantees that every implicit stage is nonexpansive ($\|D\sigma_\gamma^\ell\| \le 1$) and $I + O(h)$ under step refinement, preventing exponential blow-up of latent sensitivities. Empirically, even at fixed finite depth where activations are no longer scaled with $h$, replacing GELU with the nonexpansive piecewise-linear resolvent PL-prox consistently damps multi-step error growth in post-activation and weighted residual blocks (Tables~\ref{tab:ns-horizons} and~\ref{tab:mhd-main}), trading slight one-step accuracy for markedly tighter ten- and twenty-step rollouts.

\paragraph{Theory--training gap.}
Several boundaries separate our continuous-time guarantees from end-to-end training. Theorems~\ref{thm:convergence} and~\ref{thm:jacobian} analyze depth refinement of a \emph{fixed} continuous flow with uniformly bounded coefficients, whereas the PDE predictors are trained independently at fixed depth using normalization layers (BN or LayerNorm) that are not strictly affine during training. Moreover, the singular-value bounds in Theorem~\ref{thm:jacobian} govern latent-state backpropagation rather than parameter-gradient conditioning or optimization convergence; bridging fixed-flow discretization bounds with joint weight dynamics, for instance via variational deep limits~\cite{thorpe2023deep}, remains an important open direction.

\paragraph{Empirical scope and architectural extensions.}
Three empirical limitations merit note. First, our 1D PDE and NS studies report development/validation benchmarks (with 27 and 100 test trajectories held out for future evaluation), and 1D scores track per-run best validation error over 6000 epochs rather than final-epoch test loss. Second, the four extracted MHD planes per 3D trajectory are correlated samples rather than independent realizations, and the from-scratch Flowers and Walrus comparisons use a single seed at matched 2.9M budget rather than multi-seed or pretrained configurations. Third, while separation-structured flows unify feedforward layers, weighted and two-operator residual modules, and multiscale neural operators, extending operator-splitting derivations to non-additive architectures such as self-attention and Transformer PDE solvers~\cite{wu2024transolver,tai2025mathematical1} or state-space layers is a natural next step.

\section{Conclusion}
\label{sec:conclusion}

We analyzed four semi-implicit operator-splitting discretizations of the separation-structured neural flow of \citet{chen2026neural}, whose continuous control formulation traces back to PottsMGNet~\cite{tai2024pottsmgnet}.
The schemes recover plain feedforward networks, weighted residual networks, two-operator residual modules, and post-activation residual blocks. Identifying each implicit stage with the resolvent $(I - \gamma \alpha^\ell \psi)^{-1}$ derives the activation function directly from the numerical scheme and makes the affine term matching explicit across architectures. Under globally Lipschitz dissipative nonlinearities, all four schemes are stable and first-order convergent as $h = T/L \to 0$. With additional $C^1$ regularity, every layer Jacobian is $I + O(h)$ and the full latent-state Jacobian satisfies depth-independent singular-value bounds at fixed horizon $T$. Controlled step-refinement diagnostics validate this near-identity scaling and its breakdown under fixed activations, while PDE and turbulent fluid benchmarks highlight how residual update structure and resolvent-inspired activations jointly improve long-horizon rollout stability.

\section*{Acknowledgments}
The authors thank the Shenzhen Research Institute of Big Data and the Shenzhen Loop Area Institute for providing computational resources. The authors also gratefully acknowledge the High Performance Computing Center of Tsinghua University for providing computational resources and technical support. The authors declare no competing interests.

\section*{Funding}
The first and second authors were supported in part by the National Natural Science Foundation of China (Grant No. 12501606). The third author was supported in part by the NORCE Kompetanseoppbygging program and the Research Council of Norway (RCN) project SAPPHIRE (Grant No. 358034).

\section*{Author contributions}
\textbf{Shuang Chen:} Writing -- original draft,
Writing -- review \& editing, Visualization,
Validation, Investigation, Formal analysis, Methodology,
Conceptualization.
\textbf{Juncai He:} Writing -- review \& editing,
Writing -- original draft, Supervision, Project administration,
Methodology, Investigation, Formal analysis, Conceptualization.
\textbf{Xue-Cheng Tai:} Writing -- review \& editing,
Writing -- original draft, Supervision, Project administration,
Methodology, Investigation, Formal analysis,
Conceptualization.

\section*{Data availability}
The data and code that support the findings of this study are openly available as follows. The \texttt{MHD\_64} dataset, derived from the CATS archive~\cite{cats}, is publicly available through The Well~\cite{ohana2024well,well-mhd}, and external baseline comparisons use the public Flowers~\cite{flower-code} and Walrus~\cite{walrus-code} repositories. The periodic Navier--Stokes benchmark is the publicly available dataset of~\citet{li2021fourier}. The synthetic 1D Burgers and advection benchmarks are generated deterministically using the specifications and random seeds documented in Appendix~\ref{app:experiment-details}. All data-generation scripts, training configurations, and evaluation code supporting the figures and tables of this paper are openly available at \url{https://github.com/Observer9999/neuralflow}.

\clearpage
\appendix

\section{Convergence of Schemes I--III with a Logarithmic Nonlinearity}
\label{app:log-convergence}

We extend the convergence proof of Section~\ref{sec:convergence} to the componentwise logarithmic nonlinearity
\[
\psi(z) = -(\log z_1, \ldots, \log z_d)^{\mathsf T}, \qquad z \in (0, \infty)^d,
\]
which underlies the LogProx activation in Section~\ref{sec:pde-1d}. The logarithm is singular near zero, so the convergence argument needs a positive lower bound on the exact states where we evaluate the one-step error. Global layer stability uses the nonexpansiveness of the logarithmic activation on all real inputs. For Schemes~I--III, the stages of a step started at the exact state stay near that state as $h$ decreases. Extending this argument to Scheme~IV would require separate control of its internal affine input $\mathcal W_1 z + b_1$ to justify a logarithmic expansion there.

\begin{assumption}\label{ass:log}
Fix $T > 0$ and a strictly positive initial state $z^0 = z(0) \in (0, \infty)^d$. All affine coefficients of the chosen scheme are bounded and Lipschitz continuous in time on $[0, T]$, and $0 < \underline\alpha \le \alpha_t \le \overline\alpha < \infty$. The decay parameter $\lambda \ge 0$, coefficients, and initial state are independent of $h = T/L$, with coefficients evaluated at $t_\ell = \ell h$.
\end{assumption}

The continuous equation is
\begin{equation}\label{eq:log-flow}
\dot z = \mathcal L_t z + c_t - \alpha_t \log z,
\end{equation}
with the effective affine terms of Schemes~I--III in~\eqref{eq:drifts}.

\subsection{Positivity and Bounds for the Exact Solution}

The proof controls the size of the exact state first. Once the affine term is bounded along the trajectory, the force $-\alpha_t \log z_i$ dominates it near $z_i=0$ and pushes the state into the positive orthant. The resulting positive box provides a neighborhood where the logarithm is Lipschitz and the local error expansion is uniform.

\begin{lemma}\label{lem:log-exact}
Under Assumption~\ref{ass:log}, each continuous equation~\eqref{eq:log-flow} for Schemes~I--III admits a unique solution on $[0, T]$. Moreover, there exist constants $0 < z_{\min} \le z_{\max} < \infty$ such that
\begin{equation}\label{eq:log-exact-box}
z_{\min} \le z_i(t) \le z_{\max} \qquad (0 \le t \le T,\ 1 \le i \le d).
\end{equation}
\end{lemma}
\begin{proof}
Local existence and uniqueness hold in $(0, \infty)^d$ by continuity in $t$ and local Lipschitz continuity in $z$. On the maximal interval where $z(t) > 0$, set $E(t) = \frac12 \|z(t)\|^2$. Using $-r \log r \le e^{-1}$ for $r > 0$ and the bounded affine coefficients gives
\[
\dot E = \langle z, \mathcal L_t z + c_t \rangle - \alpha_t \sum_{i=1}^d z_i \log z_i \le C(1 + E).
\]
Gronwall's inequality bounds $\|z(t)\|$ uniformly up to time $T$, giving $z_{\max} < \infty$ and a constant $C_0$ such that $(\mathcal L_t z(t) + c_t)_i \ge -C_0$ for every component. Choose
\[
0 < z_{\min} < \min\Bigl\{1,\, \min_i z_i(0),\, \exp\bigl(-(C_0 + 1)/\underline\alpha\bigr)\Bigr\}.
\]
At the first downward crossing of $z_i = z_{\min}$,~\eqref{eq:log-flow} implies $\dot z_i \ge -C_0 - \underline\alpha \log z_{\min} > 0$, a contradiction. Hence $z(t)$ stays in $[z_{\min}, z_{\max}]^d$ and extends uniquely to $[0, T]$.
\end{proof}

\subsection{The Implicit Activation and One-Step Estimates}

Each implicit stage must be defined even when it receives an intermediate state outside the positive box. Its global Lipschitz bound will control the separation between numerical trajectories, and its expansion on the positive box will give the local error along the exact solution. For $\gamma > 0$, define $\sigma_\gamma^\ell$ componentwise as the unique positive solution of
\begin{equation}\label{eq:log-resolvent}
u + \gamma \alpha^\ell \log u = x, \qquad u > 0,\ x \in \RR.
\end{equation}

\begin{lemma}\label{lem:log-resolvent}
The scalar map $\sigma_\gamma^\ell$ is defined on all of $\RR$, maps into $(0, \infty)$, and satisfies
\begin{equation}\label{eq:log-sigma-derivative}
0 < (\sigma_\gamma^\ell)'(x) = \frac{\sigma_\gamma^\ell(x)}{\sigma_\gamma^\ell(x) + \gamma \alpha^\ell} \le 1.
\end{equation}
Its componentwise extension to $\RR^d$ is nonexpansive. For every fixed box $[a, b]^d \subset (0, \infty)^d$ and $\theta \in \{1, 2, 2/3\}$,
\begin{equation}\label{eq:log-sigma-expansion}
\sigma_{\theta h}^\ell(x) = x - \theta h \alpha^\ell \log x + O(h^2)
\end{equation}
uniformly for $x \in [a, b]^d$ and uniformly in $\ell$ as $h \to 0$.
\end{lemma}
\begin{proof}
Since $u \mapsto u + \gamma \alpha^\ell \log u$ increases strictly from $-\infty$ to $+\infty$ on $(0, \infty)$, $\sigma_\gamma^\ell$ is globally defined and positive; implicit differentiation yields~\eqref{eq:log-sigma-derivative} and nonexpansiveness. For $x \in (0, \infty)^d$, $\sigma_\gamma^\ell(x + \gamma \alpha^\ell \log x) = x$, so nonexpansiveness gives $\|\sigma_\gamma^\ell(x) - x\| \le \gamma \alpha^\ell \|\log x\|$. On $[a, b]^d$ with $\gamma = \theta h$, this implies $u - x = O(h)$, so $u \in [a/2, 2b]^d$ for all small $h$. Lipschitz continuity of $\log$ on $[a/2, 2b]^d$ and~\eqref{eq:log-resolvent} then give
\[
\|u - x + \theta h \alpha^\ell \log x\| = \theta h \alpha^\ell \|\log u - \log x\| = O(h^2).
\]
\end{proof}

All stages of Schemes~I--III are thus well defined for every $h > 0$. Schemes~I and~III obtain positive primary iterates from their final activation. Scheme~II averages a positive activation output with a positive, damped copy of the previous state. Letting $M_W$ bound the norms of all linear coefficients and $d_h = (1 + 2\lambda h)^{-1}$, nonexpansiveness yields the global stability estimates
\begin{align}
\Lip(\Phi_{\ell, h}^{\mathrm{I}}) &\le 1 + h M_W, \notag\\
\Lip(\Phi_{\ell, h}^{\mathrm{II}}) &\le \tfrac12(d_h + 1 + 2h M_W), \notag\\
\Lip(\Phi_{\ell, h}^{\mathrm{III}}) &\le \tfrac12\bigl(d_h + (1 + 2h M_W)^2\bigr), \label{eq:log-stability}
\end{align}
each at most $1 + C h$ for $0 < h \le 1$.

For consistency, start one step at the exact state $z = z(t_\ell) \in [z_{\min}, z_{\max}]^d$ with coefficients frozen at $t_\ell$. Every explicit increment is $O(h)$, and Lemma~\ref{lem:log-resolvent} shows that each implicit stage moves a state inside a fixed positive box by $O(h)$. Hence all intermediate stages of this exact-start step lie in a common positive neighborhood of $[z_{\min}, z_{\max}]^d$ for sufficiently small $h$, so~\eqref{eq:log-sigma-expansion} applies throughout. Expanding as in Proposition~\ref{prop:one-step} gives
\begin{align*}
\Phi_{\ell, h}^{\mathrm{I}}(z) &= z + h(\mathcal W z + b - \alpha \log z) + O(h^2), \\
\Phi_{\ell, h}^{\mathrm{II}}(z) &= z + h\bigl((\mathcal W - \lambda I) z + b - \alpha \log z\bigr) + O(h^2), \\
\Phi_{\ell, h}^{\mathrm{III}}(z) &= z + h\bigl((\mathcal W_1 + \mathcal W_2 - \lambda I) z + b_1 + b_2 - \alpha \log z\bigr) + O(h^2),
\end{align*}
with Scheme~III combining $-\frac13 h \alpha \log z$ from the internal activation and $-\frac23 h \alpha \log z$ from the outer activation.

\subsection{First-Order Convergence}

The error recurrence compares two updates at each layer. A layer started from the exact state has a local error controlled by the expansion in the positive box. The difference between that update and the one started from the numerical state is controlled by the global stability bound~\eqref{eq:log-stability}.

\begin{theorem}\label{thm:log-convergence}
Under Assumption~\ref{ass:log}, Schemes~I--III with the logarithmic implicit activation converge to their respective equations~\eqref{eq:log-flow}: there exist $h_* > 0$ and $C_T < \infty$, independent of $h$ and $L$, such that
\[
\max_{0 \le \ell \le L} \|z^\ell - z(t_\ell)\| \le C_T h, \qquad h = T/L \le h_*.
\]
\end{theorem}
\begin{proof}
On the positive neighborhood of the exact trajectory, the continuous vector field is uniformly Lipschitz in state and time, so $z(t_\ell + h) = z(t_\ell) + h f_s(t_\ell, z(t_\ell)) + O(h^2)$. Combining this with the one-step expansions yields $\|\Phi_{\ell, h}^s(z(t_\ell)) - z(t_{\ell+1})\| \le C_\tau h^2$ for $h \le h_* \le 1$. With $e^\ell = z(t_\ell) - z^\ell$ and global stability~\eqref{eq:log-stability} (taking $C > 0$),
\[
\|e^{\ell+1}\| \le (1 + C h)\|e^\ell\| + C_\tau h^2 \implies \|e^n\| \le \frac{C_\tau}{C}(e^{CT} - 1) h.
\]
\end{proof}

Theorem~\ref{thm:log-convergence} gives first-order accuracy for the LogProx layers in Schemes~I--III when they refine a fixed logarithmic flow from positive initial data. The error bound and~\eqref{eq:log-exact-box} together imply $z_i^\ell \ge z_{\min}/2$ for all layers at sufficiently small $h$. Thus the numerical states remain uniformly away from the singularity as depth increases.

\subsection{ReLU Limit of the Logarithmic Implicit Activation}
\label{app:log-relu-limit}

The next estimate relates the LogProx activation used in the one-dimensional experiments to ReLU. It measures how close they are over a bounded range of stage inputs as the activation scale decreases. Setting $\beta = \gamma \alpha^\ell > 0$, let $\sigma_\beta^{\log}(x)$ denote the positive solution of $u + \beta \log u = x$, and write $\operatorname{ReLU}(x) = \max\{x, 0\}$.

\begin{proposition}\label{prop:log-relu-limit}
As $\beta \downarrow 0$, $\sigma_\beta^{\log}$ converges to $\operatorname{ReLU}$ pointwise on $\RR$ and uniformly on every bounded interval: for any $R > 0$ and $0 < \beta \le e^{-1}$,
\begin{equation}\label{eq:log-relu-uniform}
\sup_{|x| \le R} \bigl|\sigma_\beta^{\log}(x) - \operatorname{ReLU}(x)\bigr|
\le \beta \max\bigl\{\log(1/\beta),\, \log\max\{1, R\}\bigr\}.
\end{equation}
Convergence is not uniform on all of $\RR$.
\end{proposition}
\begin{proof}
Let $F_\beta(u) = u + \beta \log u$ and $\rho_\beta = \sigma_\beta^{\log}(0)$. For $r_\beta = \beta \log(1/\beta)$ and $0 < \beta \le e^{-1}$, we have $F_\beta(r_\beta) = \beta \log\log(1/\beta) \ge 0$, hence $0 < \rho_\beta \le \beta \log(1/\beta)$. For $x \le 0$, monotonicity yields $0 < \sigma_\beta^{\log}(x) \le \rho_\beta$. For $0 \le x \le 1$, $u \in (0, 1]$ gives $u - x = -\beta \log u \ge 0$, and $(\sigma_\beta^{\log})'(x) \le 1$ implies $u - x$ decreases with $x$, attaining its maximum $\rho_\beta$ at $x = 0$. For $x \ge 1$, $1 \le u \le x$ gives $0 \le x - u = \beta \log u \le \beta \log x$. Combining these three regimes proves~\eqref{eq:log-relu-uniform}. Finally, for fixed $\beta > 0$ and $x = F_\beta(u)$ with $u \ge 1$, $\operatorname{ReLU}(x) - \sigma_\beta^{\log}(x) = \beta \log u \to \infty$ as $u \to \infty$, ruling out global uniform convergence.
\end{proof}

In Schemes~I--III, $\beta = \theta h \alpha^\ell \to 0$ uniformly across layers, so LogProx approaches ReLU uniformly on bounded sets. On positive inputs ReLU acts as the identity. On positive boxes LogProx also contributes the first-order increment $-\theta h \alpha^\ell \log x$, whose accumulation across layers produces the logarithmic term in~\eqref{eq:log-flow}.

\clearpage
\section{Concrete Hidden-Layer Instantiations of Scheme I: MLP, CNN, FNO, and MgNO}
\label{app:schemeI-instantiations}

Fixing the logarithmic nonlinearity $\psi(z) = -\log z$ from Appendix~\ref{app:log-convergence} in~\eqref{eq:1} and varying only the parameterization of the linear operator $\mathcal L_t$ shows concretely how Scheme~I recovers fully connected (MLP), convolutional (CNN), Fourier neural operator (FNO), and multigrid neural operator (MgNO) hidden layers. Each implicit nonlinear stage yields the step-dependent LogProx activation whose smoothing scale varies with the time step $h = T/L$. Throughout this appendix we consider dimension-preserving hidden layers on a fixed spatial discretization and omit normalization, comparing the MLP and CNN instantiations against their standard ReLU counterparts. The same four linear-operator parameterizations apply verbatim to any globally Lipschitz dissipative nonlinearity $\psi$ under Assumption~\ref{ass:global} and to Schemes~II--III (and to Scheme~IV once $\mathcal L_t$ is factored as $\mathcal W_{2,t}\mathcal W_{1,t}$), directly underpinning the 1D CNN and 2D MgNO experiments of Section~\ref{sec:numerics}.

\subsection{Unified Scheme I Form with LogProx Activation}

Applying the componentwise logarithm to a positive latent state gives the continuous logarithmic flow~\eqref{eq:log-flow},
\[
\dot z = \mathcal L_t z + c_t - \alpha_t \log z, \qquad h = T/L.
\]
Freezing coefficients at $t_\ell = \ell h$, Scheme~I~\eqref{eq:stagesI} applies an explicit affine step followed by an implicit logarithmic step:
\[
y^\ell = (I + h \mathcal L^\ell) z^\ell + h c^\ell,
\qquad
z^{\ell+1} + h \alpha^\ell \log z^{\ell+1} = y^\ell.
\]
Recall from Appendix~\ref{app:log-relu-limit} that for $\beta > 0$, the scalar LogProx map $\sigma_\beta^{\log}(x)$ is defined as the unique positive solution of $u + \beta \log u = x$ (coinciding with $\sigma_h^\ell$ in~\eqref{eq:log-resolvent} when $\beta = h \alpha^\ell$), extended componentwise to $\RR^d$. Because $u \mapsto u + \beta \log u$ increases strictly from $-\infty$ to $+\infty$ on $(0, \infty)$, its range covers all of $\RR$; hence $\sigma_{h\alpha^\ell}^{\log}(y^\ell)$ is well defined and strictly positive even when components of the intermediate affine output $y^\ell$ are negative. Eliminating $y^\ell$ yields the exact layer identity for every $h > 0$:
\begin{equation}\label{eq:schemeI-log-unified}
\boxed{
z^{\ell+1} = \sigma_{h\alpha^\ell}^{\log}\bigl(K_h^\ell z^\ell + b_h^\ell\bigr),
\qquad
K_h^\ell = I + h \mathcal L^\ell,
\quad
b_h^\ell = h c^\ell.
}
\end{equation}
Specializing $\mathcal L^\ell$ immediately produces the four hidden-layer forms below.

\subsection{Four Hidden-Layer Parameterizations}

\paragraph{MLP (dense weights).}
Take $\mathcal L^\ell = A^\ell \in \RR^{d \times d}$ to be a square matrix acting on the latent vector, and set $W_h^\ell = I + h A^\ell$. Equation~\eqref{eq:schemeI-log-unified} becomes the standard fully connected hidden layer
\[
z^{\ell+1} = \sigma_{h\alpha^\ell}^{\log}\bigl(W_h^\ell z^\ell + h c^\ell\bigr),
\]
with the identity term absorbed into $W_h^\ell$. Input, output, or width-changing layers are handled separately by the lifting operator $\mathcal P$, readout operator $\mathcal R$, or explicit dimension-changing projections.

\paragraph{CNN (identity absorbed into the center kernel tap).}
On a fixed spatial grid with compatible boundary handling (such as periodic or zero padding), take a channel-preserving, resolution-preserving, stride-1 convolution $\mathcal L^\ell z = a^\ell * z$ with an odd-sized kernel. Let $\delta$ denote the identity convolution kernel equal to the channel identity matrix at the center tap and zero elsewhere. Since $\delta * z = z$,~\eqref{eq:schemeI-log-unified} gives
\[
z^{\ell+1} = \sigma_{h\alpha^\ell}^{\log}\bigl((\delta + h a^\ell) * z^\ell + h c^\ell\bigr).
\]
The effective kernel $\delta + h a^\ell$ preserves both the local support and the spatial weight sharing of standard convolutions; standard channelwise biases correspond to choosing $c^\ell$ constant across spatial locations.

\paragraph{FNO (pointwise channel mixing and spectral branch).}
Viewing $z^\ell$ as a discretized spatial field, take $\mathcal L^\ell z = A^\ell z + \mathcal F^{-1}(R^\ell \mathcal F z)$, where $A^\ell$ mixes channels pointwise ($1 \times 1$ linear transformation) and $R^\ell$ acts linearly on the retained Fourier modes (preserving conjugate symmetry for real-valued fields). Substituting into~\eqref{eq:schemeI-log-unified} gives
\[
z^{\ell+1} = \sigma_{h\alpha^\ell}^{\log}\!\left[(I + h A^\ell) z^\ell + \mathcal F^{-1}\bigl((h R^\ell) \mathcal F z^\ell\bigr) + h c^\ell\right],
\]
recovering the Fourier layer structure of~\citet{li2021fourier} (Sections~3--5) with effective branch weights $I + h A^\ell$ and $h R^\ell$ (and $c^\ell = 0$ in bias-free layers). Varying $h$ refines network depth while keeping the spatial grid, Fourier mode truncation, and discrete Fourier transform fixed. Because the main architecture and experiments of~\citet{li2021fourier} use ReLU, LogProx acts here as a smooth, step-dependent approximation of that activation.

\paragraph{MgNO (linear V-cycle with an identity pathway).}
Fix the multigrid parameters $\theta^\ell$, start from zero initial guess, and omit internal biases (or absorb affine offsets into $c^\ell$). Since linear smoothing $u \leftarrow u + B(f - A u)$, residual restriction $f_c = R(f - A u)$, and coarse-grid correction $u \leftarrow u + P u_c$ are each linear in the input $f$, a single V-cycle defines a linear operator $\mathcal V_{\theta^\ell}$. Setting $\mathcal L^\ell = \mathcal V_{\theta^\ell}$ yields
\[
z^{\ell+1} = \sigma_{h\alpha^\ell}^{\log}\bigl(z^\ell + h \mathcal V_{\theta^\ell} z^\ell + h c^\ell\bigr).
\]
This construction preserves the multiscale operations inside $\mathcal V_{\theta^\ell}$ exactly, while the outer effective linear operator is $I + h \mathcal V_{\theta^\ell}$. Compressing $I + h \mathcal V_{\theta^\ell}$ back into a single V-cycle of identical parameter budget would require additional justification; conversely, at a fixed reference step $h > 0$, exactly matching a prescribed linear V-cycle operator $\mathcal M^\ell$ algebraically corresponds to setting $\mathcal L^\ell = (\mathcal M^\ell - I)/h$. Furthermore, because the configurations listed in Appendix~F (Table~7) of~\citet{he2024mgno} use GELU rather than ReLU, the logarithmic instantiation above should be termed \emph{LogProx-MgNO}: since $\sigma_\beta^{\log}$ converges to ReLU rather than GELU as $\beta \downarrow 0$, this construction does not claim to approximate GELU-based MgNO.

\subsection{Two Distinct Limits and Architectural Scope}

Comparing these hidden-layer instantiations with standard networks requires keeping two mathematically distinct limits separate.

\paragraph{Smooth approximation of a single activation.}
By Lemma~\ref{lem:log-resolvent} and Proposition~\ref{prop:log-relu-limit}, for fixed $\beta = h \alpha^\ell > 0$,
\[
0 < (\sigma_\beta^{\log})'(x) = \frac{\sigma_\beta^{\log}(x)}{\sigma_\beta^{\log}(x) + \beta} < 1,
\]
and $\sigma_\beta^{\log}(x) \to \max(x, 0)$ uniformly on every bounded interval as $\beta \downarrow 0$. Finite-step LogProx is therefore a smooth approximation to ReLU at the level of an individual activation map. However, when network depth $L$ increases simultaneously, approximation errors propagate across layers; single-activation convergence alone does not prove convergence of an entire LogProx network to a fixed-weight ReLU network.

\paragraph{Consistent discretization of a fixed continuous flow.}
Under Assumption~\ref{ass:log} (a strictly positive initial latent state $z(0) \in (0, \infty)^d$, bounded time-Lipschitz affine coefficients, $0 < \underline\alpha \le \alpha_t \le \overline\alpha < \infty$, and fixed total horizon $T$), Lemma~\ref{lem:log-exact} ensures that the exact solution of~\eqref{eq:log-flow} remains in a positive box $[z_{\min}, z_{\max}]^d$ away from zero. One step of Scheme~I from the exact state obeys
\[
\Phi_{\ell, h}^{\mathrm{I}}(z) = z + h\bigl(\mathcal L^\ell z + c^\ell - \alpha^\ell \log z\bigr) + O(h^2),
\]
and combining this local estimate with nonexpansiveness of $\sigma_{h\alpha^\ell}^{\log}$ establishes the global $O(h)$ convergence of Theorem~\ref{thm:log-convergence}. Note that the positivity hypothesis applies to the lifted initial state $z(0) = \mathcal P v$; for signed physical inputs $v$, applying Theorem~\ref{thm:log-convergence} requires specifying how the lifting map ensures $z(0) > 0$. All four linear-operator parameterizations above follow this identical convergence argument once their continuous operators are bounded and Lipschitz continuous in time.

\paragraph{Architectural scope.}
Mechanisms whose mixing operators depend nonlinearly on the state itself---such as self-attention or multiplicative gating---fall outside the linear-operator flow~\eqref{eq:1} and require nonlinear-operator generalizations~\cite{tai2025mathematical1}.

\clearpage
\section{Standard Explicit ResNet as an Inconsistent Discretization}
\label{app:inconsistent-resnet}

Having derived four architectures from \emph{consistent} semi-implicit splitting discretizations of the separation-structured flow, we now examine the commonly used single-operator explicit residual block through the same lens. In contrast to Schemes~I--IV, we show that this standard explicit residual update corresponds to a discretization whose local truncation error does not vanish as $h \to 0$; that is, it is \emph{inconsistent} with the underlying separation-structured flow.

Consider the separation-structured flow (setting $\alpha_t \equiv 1$ without loss of generality)
\begin{equation}\label{eq:resnet-flow}
\frac{dz}{dt} = \mathcal W_t z + b_t + \psi(z),
\end{equation}
where $z = z(t) \in \RR^d$, $\mathcal W_t$ is a linear operator, $b_t$ is a bias vector, and $\psi : \RR^d \to \RR^d$ is a smooth nonlinear map. The standard single-operator explicit residual block
\begin{equation}\label{eq:resnet-block}
z^{\ell+1} = z^\ell + \sigma\bigl(\mathcal W^\ell z^\ell + b^\ell\bigr)
\end{equation}
arises formally from the explicit two-stage scheme
\begin{equation}\label{eq:resnet-scheme}
\begin{cases}
\dfrac{z^{\ell+\frac12} - z^\ell}{h} = \mathcal W^\ell z^\ell + b^\ell, \\[8pt]
\dfrac{z^{\ell+1} - z^\ell}{h} = \psi\bigl(z^{\ell+\frac12}\bigr),
\end{cases}
\end{equation}
in which the affine part is advanced by an explicit Euler substep and the nonlinear part is then applied \emph{explicitly} relative to $z^\ell$, whereas Scheme~I treats the nonlinear part implicitly from $z^{\ell+\frac12}$. Eliminating the intermediate stage gives the single-step map
\begin{equation}\label{eq:resnet-combined}
z^{\ell+1} = z^\ell + h\,\psi\bigl((I + h \mathcal W^\ell) z^\ell + h b^\ell\bigr),
\end{equation}
which takes the residual form~\eqref{eq:resnet-block} once the step-size scaling and effective affine parameters are absorbed into $\sigma$, $\mathcal W^\ell$, and $b^\ell$. We now verify by a local truncation error analysis that~\eqref{eq:resnet-scheme} is inconsistent with~\eqref{eq:resnet-flow}.

Fix a time level $t_\ell = t$ with $t_{\ell+1} = t + h$, freeze $\mathcal W = \mathcal W_t$ and $b = b_t$, and start from the exact state $z = z(t)$. The first stage of~\eqref{eq:resnet-scheme} yields $z^{\ell+\frac12} = z + h(\mathcal W z + b)$, and substituting into the second stage gives
\[
z^{\ell+1} = z + h\,\psi\bigl(z + h(\mathcal W z + b)\bigr).
\]
Expanding $\psi$ around $z$ via its Jacobian $D\psi(z)$,
\[
\psi\bigl(z + h(\mathcal W z + b)\bigr) = \psi(z) + h D\psi(z)(\mathcal W z + b) + O(h^2),
\]
produces the numerical one-step expansion
\[
z^{\ell+1} = z + h \psi(z) + h^2 D\psi(z)(\mathcal W z + b) + O(h^3).
\]
On the other hand, Taylor expansion of the exact solution $z(t + h)$ of~\eqref{eq:resnet-flow} gives
\[
z(t + h) = z + h \dot z(t) + O(h^2) = z + h\bigl(\mathcal W z + b + \psi(z)\bigr) + O(h^2).
\]
Subtracting the exact expansion from the numerical one yields
\[
z^{\ell+1} - z(t + h) = -h(\mathcal W z + b) + O(h^2),
\]
whose leading defect is $-h(\mathcal W z + b) = O(h)$ rather than $O(h^2)$. Following~\eqref{eq:tau}, the local truncation error is therefore
\begin{equation}\label{eq:resnet-lte}
\frac{z^{\ell+1} - z(t + h)}{h} = -(\mathcal W z + b) + O(h)
\;\xrightarrow{\;h \to 0\;}\; -(\mathcal W z + b) \neq 0,
\end{equation}
unless $\mathcal W z + b \equiv 0$ identically. Thus the local truncation error fails to vanish and~\eqref{eq:resnet-scheme} is inconsistent with~\eqref{eq:resnet-flow}. In effect, the combined update~\eqref{eq:resnet-combined} is a consistent discretization only of the \emph{reduced} flow $\dot z = \psi(z)$, in which the affine term $\mathcal W z + b$ has been demoted from an $O(1)$ contribution to the dynamics to an $O(h)$ perturbation inside the activation's argument. Because an inconsistent scheme does not converge to the solution of the target initial-value problem under step refinement,~\eqref{eq:resnet-block} does not approximate~\eqref{eq:resnet-flow} as depth increases. By contrast, our semi-implicit splitting schemes invert $I - \gamma \alpha^\ell \psi$ implicitly (or combine parallel branch averaging with semi-implicit stages), achieving an $O(h)$ local truncation error ($O(h^2)$ one-step defect) and restoring first-order global convergence.

\clearpage
\section{Proofs of the Jacobian and Gradient Propagation Results}
\label{app:jacobian-proofs}

The full-depth estimate in Theorem~\ref{thm:jacobian} depends on a uniform bound on how much a single layer can change a perturbation. Each scheme arranges the affine, skip, and activation stages differently, so the proof tracks their derivatives through the complete layer map. Throughout this appendix, Assumption~\ref{ass:global} and~\eqref{eq:smooth} hold with $0 < h \le h_0$.

\subsection{Derivative of the Implicit Activation}

The resolvent derivative gives the linearized response of an activated stage. Set $q = \overline\alpha M_\psi$. Differentiating~\eqref{eq:implicit-eq} with respect to the stage input $x$ at the output $u = \sigma_\gamma^\ell(x)$ gives
\begin{equation}\label{eq:dsigma}
D\sigma_\gamma^\ell(x) = \bigl(I - \gamma \alpha^\ell D\psi(u)\bigr)^{-1}.
\end{equation}
Differentiating dissipativity~\eqref{eq:dissipative} along any direction $v \in \RR^d$ yields $\langle D\psi(u) v, v \rangle \le 0$, whence $\langle (I - \gamma \alpha^\ell D\psi(u)) v, v \rangle \ge \|v\|^2$. In finite dimensions this ensures invertibility with inverse norm at most one, and the implicit function theorem justifies differentiability. Writing $Q = D\sigma_\gamma^\ell(x)$, we obtain uniformly over states and steps:
\begin{equation}\label{eq:Qbound}
\|Q\| \le 1, \qquad \|Q - I\| = \|\gamma \alpha^\ell D\psi(u) Q\| \le \gamma q.
\end{equation}
The first bound gives a gain of at most one through the activation. The second shows that the activation transmits each perturbation almost unchanged at small stage sizes, which also gives a lower bound on its gain.

\subsection{Layer Jacobians for All Four Schemes}

The chain rule multiplies derivatives along sequential stages, and branch averaging takes the same average of the branch derivatives. Let $J_\ell^s = D\Phi_{\ell, h}^s(z^\ell)$, let $M_W$ bound all linear coefficient norms, and set $d_h = (1 + 2\lambda h)^{-1}$. Below, $Q$, $Q_i$, and $Q_o$ denote activation derivatives evaluated at their respective stage inputs. The derivative of each affine step is its linear part, and the bias affects the input at which the next activation is differentiated.

\paragraph{Scheme I.}
With $Q = D\sigma_h^\ell$, $J_\ell^{\mathrm{I}} = Q(I + h \mathcal W^\ell)$, so $J_\ell^{\mathrm{I}} - I = (Q - I) + h Q \mathcal W^\ell$ gives
\begin{equation}\label{eq:JI}
\|J_\ell^{\mathrm{I}} - I\| \le h(q + M_W).
\end{equation}

\paragraph{Scheme II.}
With $Q = D\sigma_{2h}^\ell$, $J_\ell^{\mathrm{II}} = \frac12 d_h I + \frac12 Q(I + 2h \mathcal W^\ell)$. Using $|d_h - 1| \le 2\lambda h$ yields
\begin{equation}\label{eq:JII}
\|J_\ell^{\mathrm{II}} - I\| \le h(\lambda + q + M_W).
\end{equation}

\paragraph{Scheme III.}
Set $E_j = I + 2h \mathcal W_j^\ell$, with both $Q_i$ and $Q_o$ at scale $2h/3$. Then $J_\ell^{\mathrm{III}} = Q_o H$, where $H = \frac12(d_h I + E_2 Q_i E_1)$. The identity $E_2 Q_i E_1 - I = (E_2 - I) Q_i E_1 + (Q_i - I) E_1 + (E_1 - I)$ implies $\|H - I\| \le h\lambda + h(M_W + q/3)(1 + 2h M_W) + h M_W$. Writing $Q_o H - I = Q_o(H - I) + (Q_o - I)$ gives
\begin{equation}\label{eq:JIII}
\|J_\ell^{\mathrm{III}} - I\| \le h\bigl[\lambda + (M_W + q/3)(1 + 2 h_0 M_W) + M_W + 2q/3\bigr].
\end{equation}

\paragraph{Scheme IV.}
With $Q_i$ and $Q_o$ at scale $h$, $J_\ell^{\mathrm{IV}} = Q_o(I + h \mathcal W_2^\ell Q_i \mathcal W_1^\ell)$. Although $\mathcal W_1^\ell$ and $\mathcal W_2^\ell$ need not be close to $I$, the residual branch carries the factor $h$, yielding
\begin{equation}\label{eq:JIV}
\|J_\ell^{\mathrm{IV}} - I\| \le h(q + M_W^2).
\end{equation}
The identity contribution arises from the explicit affine step in Scheme~I, from the average of the skip and transformed branches in Schemes~II and~III, and from the skip addition in Scheme~IV. The remaining derivative terms are of order $h$ in each case. Combining~\eqref{eq:JI}--\eqref{eq:JIV} gives a bound $\|J_\ell^s-I\|\le Kh$ with $K$ independent of the layer index and the depth.

\subsection{Proof of Theorem~\ref{thm:jacobian} and First-Order Product Expansion}

The bounds for an individual layer control the smallest and largest factors by which it can change a perturbation. These factors multiply through the network. Since the deviation of each factor from one is proportional to $h$, the product is controlled by the total time $Lh$.

\begin{proof}[Proof of Theorem~\ref{thm:jacobian}]
Omitting the scheme superscript, write $J_{\mathrm{lat}} = J_{L-1} \cdots J_0$ with $L h = T$ and $K h \le 1/2$. For each layer,~\eqref{eq:layeridentity} yields $(1 - K h)\|v\| \le \|J_\ell v\| \le (1 + K h)\|v\|$. Applying these inequalities inductively produces $(1 - K h)^L \|v\| \le \|J_{\mathrm{lat}} v\| \le (1 + K h)^L \|v\|$. Since $\log(1 - x) \ge -2x$ for $0 \le x \le 1/2$ and $\log(1 + x) \le x$,~\eqref{eq:twosided} follows immediately. In particular, $J_{\mathrm{lat}}$ is invertible, and the transpose shares the same singular values. Writing $J_\ell = I + E_\ell$ with $\|E_\ell\| \le K h$ and expanding the noncommutative product gives
\[
\|J_{\mathrm{lat}} - I\| \le (1 + K h)^L - 1 \le e^{KT} - 1,
\]
proving~\eqref{eq:identitydistance}.
\end{proof}

The product expansion also identifies how perturbations of the individual layer Jacobians contribute to the overall derivative. Terms with one perturbed factor add, and terms with two or more factors account for interactions between layers.

\begin{corollary}[First-order product expansion]\label{cor:product-expansion}
Under the hypotheses of Theorem~\ref{thm:jacobian} with $K h \le 1/2$, the latent-state Jacobian satisfies
\[
J_{\mathrm{lat}} = I + \sum_{\ell=0}^{L-1} (J_\ell - I) + \mathcal E,
\qquad \|\mathcal E\| \le e^{KT} - 1 - KT,
\]
without any commutativity assumption on the factors. The remainder bound is $O((KT)^2)$ as $KT \to 0$.
\end{corollary}
\begin{proof}
Expanding $\prod_{\ell=0}^{L-1}(I + E_\ell)$ with $\|E_\ell\| \le K h$ and bounding all terms of degree at least two in $E_\ell$ gives $\|\mathcal E\| \le \sum_{k=2}^L \binom{L}{k} (K h)^k = (1 + K h)^L - 1 - L K h \le e^{KT} - 1 - KT$.
\end{proof}

When $KT$ is small, the sum of the layerwise deviations gives a first-order approximation of the change in latent sensitivity over the entire network. The error bound depends on the accumulated scale $KT$, which stays fixed under depth refinement at fixed $T$.

\clearpage
\section{When Do Skip Connections and Activations Guarantee a Near-Identity Jacobian?}
\label{app:skip-jacobian-comparison}

Theorem~\ref{thm:jacobian} establishes that under depth refinement at fixed horizon $T = Lh$ ($h \to 0$), Schemes~I--IV satisfy the uniform single-layer estimate $\|J_\ell^s - I\| \le K h$ and the depth-independent two-sided singular-value bounds $e^{-2KT}\|v\| \le \|J_{\mathrm{lat}} v\| \le e^{KT}\|v\|$ for the full latent-state Jacobian $J_{\mathrm{lat}} = J_{L-1}^s \cdots J_0^s$. Retaining the same depth-refinement protocol and norm convention $\|\cdot\|$ (Euclidean vector norm and induced spectral operator norm), this appendix examines when classical feedforward and residual architectures do or do not share these uniform guarantees, clarifying the scope and theoretical advantages of the proposed splitting schemes.

\subsection{Positive Control and the Necessity of Step-Size Scaling}

Consider first a same-dimension residual block with an unactivated identity skip routed directly to the output and a residual branch scaled by $h = T/L$, such as a step-scaled pre-activation ResNet~\cite{he2016preact} or an explicit Euler discretization of a composition-structured neural ODE:
\[
\Phi_{\ell, h}(z) = z + h F_\ell(z).
\]
If each layer is differentiable along the trajectory and $\|D F_\ell(z^\ell)\| \le C$ uniformly across layers and step sizes, then
\[
J_\ell = I + h D F_\ell(z^\ell), \qquad \|J_\ell - I\| \le C h.
\]
Hence every layer scales any unit direction by a factor in $[1 - C h, 1 + C h]$. Writing $J_{\mathrm{lat}} = J_{L-1} \cdots J_0$, whenever $C h \le 1/2$ the same product estimate as in Appendix~\ref{app:jacobian-proofs} gives
\[
e^{-2CT}\|v\| \le (1 - C h)^L \|v\| \le \|J_{\mathrm{lat}} v\| \le (1 + C h)^L \|v\| \le e^{CT}\|v\|.
\]
Thus a step-scaled residual block without an outer activation already possesses both the single-layer near-identity property and depth-independent two-sided singular-value bounds.

The step factor $h = T/L$, however, plays an essential role. For a standard \emph{unscaled} explicit residual block
\[
z^{\ell+1} = z^\ell + \mathcal W_2^\ell \sigma(\mathcal W_1^\ell z^\ell + b_1^\ell) + b_2^\ell
\]
whose weights are not scaled with depth $L$, the single-layer Jacobian $J_\ell = I + \mathcal W_2^\ell D\sigma(\cdot)\mathcal W_1^\ell$ deviates from $I$ by $O(1)$ and enjoys no uniform depth-independent bounds. Indeed, take $d = 1$ with $\sigma = \operatorname{ReLU}$, $\mathcal W_1^\ell = 1$, $b_1^\ell = 0$, and $z^0 > 0$ (embedding this scalar update into the first coordinate with zero residual on the remaining coordinates extends every example below to any latent dimension $d \ge 1$):
\begin{itemize}
\item Setting $\mathcal W_2^\ell = -1$ and $b_2^\ell = 1$ gives $z^1 = z^0 - z^0 + 1 = 1 > 0$ and $z^\ell = 1 > 0$ for all $\ell \ge 1$, so ReLU is evaluated strictly in $(0, \infty)$ at every layer, yet $J_\ell = 1 - 1 = 0$ and $\sigma_{\min}(J_{\mathrm{lat}}) = 0$ for every $L \ge 1$.
\item Setting $b_2^\ell = 0$ and $\mathcal W_2^\ell = -\beta$ with $\beta \in (0, 1)$ keeps $z^\ell = (1 - \beta)^\ell z^0 > 0$ for all $\ell$, yielding a singular value $(1 - \beta)^L \to 0$ as $L \to \infty$ (no depth-independent lower bound).
\item Setting $b_2^\ell = 0$ and $\mathcal W_2^\ell = \beta > 0$ keeps $z^\ell = (1 + \beta)^\ell z^0 > 0$ for all $\ell$, yielding a singular value $(1 + \beta)^L \to \infty$ as $L \to \infty$ (no depth-independent upper bound).
\end{itemize}

\subsection{Fixed-Activation Counterexamples: Post-Activation ResNets and PlainNet}

When an $h$-independent activation is applied at the layer output, uniform near-identity and depth-independent lower Jacobian bounds fail even when the affine or residual increment is scaled by $h = T/L$.

\paragraph{Classical post-activation ResNet with fixed post-addition ReLU.}
We compare the unactivated residual block above against the classical post-activation residual block~\cite{he2016deep} using the \emph{identical} residual branch, initial state, and step size, changing only whether a fixed ReLU follows residual addition. Take the scalar constant residual $F_\ell(z) = -1$ (realized by zero linear weights and constant bias $-1$), fix $T = 2$ with $h = 2/L$, and choose the initial state $z^0 = \sqrt{2}$. Table~\ref{tab:post-relu-counterexample} summarizes the two updates.

\begin{table}[htbp]
\caption{Controlled comparison on the identical residual branch $F_\ell(z) = -1$ ($T = 2$, $h = 2/L$, $z^0 = \sqrt{2}$): unactivated identity skip versus fixed post-addition ReLU.}
\label{tab:post-relu-counterexample}
\centering
\begin{tabular}{@{}lcc@{}}\toprule
Layer update & Output after $L$ layers ($x > 0$) & Full-depth derivative at $x = \sqrt{2}$ \\\midrule
$z^{\ell+1} = z^\ell - h$ & $x - 2$ & $1$ \\
$z^{\ell+1} = \operatorname{ReLU}(z^\ell - h)$ & $\max(x - 2, 0)$ & $0$ \\
\bottomrule\end{tabular}
\end{table}

For the second row, induction shows that for every $x > 0$ and $0 \le k \le L$, the $k$-th layer output is $z^k(x) = \max(x - k h, 0)$ (when $x - k h < 0$, $\max(x - k h, 0) - h = -h < 0$, whose ReLU is $0 = \max(x - (k+1)h, 0)$). Because $x = \sqrt{2} < 2$, at least one layer has strictly negative pre-activation; at that layer $J_\ell = 0$ and $|J_\ell - 1| = 1$, ruling out any uniform $K h$ bound as $L \to \infty$. Moreover, the entire open neighborhood $(0, 2)$ of $\sqrt{2}$ is mapped to $0$, so the full-depth derivative and minimum singular value at $x = \sqrt{2}$ both vanish. Embedding this scalar map into the first coordinate (leaving the remaining $d - 1$ coordinates unchanged) annihilates a perturbation direction in any dimension $d \ge 1$.

Choosing the irrational initial value $z^0 = \sqrt{2}$ eliminates any nondifferentiability at the ReLU kink: prior to the first truncation, each pre-activation equals $\sqrt{2} - (k+1)h$, where $(k+1)h = 2(k+1)/L$ is rational and therefore never equals $\sqrt{2}$; at the truncating layer and every subsequent layer, the pre-activation is strictly negative (equaling $-h < 0$ thereafter). Hence every ReLU along the entire trajectory is evaluated at a strictly differentiable point. This counterexample rules out a \emph{uniform} guarantee for the fixed post-ReLU architecture class, while allowing individual networks on specific inputs to remain on the positive half-line.

\paragraph{Plain feedforward networks with fixed activations.}
For a feedforward layer without an external skip, $z^{\ell+1} = \sigma\bigl((I + h \mathcal W^\ell) z^\ell + h b^\ell\bigr)$, with an $h$-independent componentwise activation $\sigma$, wherever $\sigma$ is differentiable at $u^\ell = (I + h \mathcal W^\ell) z^\ell + h b^\ell$ we have
\[
J_\ell = D\sigma(u^\ell)(I + h \mathcal W^\ell), \qquad
\|J_\ell - I\| \ge \|D\sigma(u^\ell) - I\| - h \|D\sigma(u^\ell)\|\,\|\mathcal W^\ell\|,
\]
which remains $\Omega(1)$ as $h \to 0$ whenever $D\sigma(u^\ell) \neq I$:
\begin{itemize}
\item For fixed ReLU, the counterexample $z^{\ell+1} = \operatorname{ReLU}(z^\ell - h)$ above (with $\mathcal W^\ell = 0$ and $b^\ell = -1$) is already an instance of this feedforward form, avoiding all kinks while giving $|J_\ell - 1| = 1$ and $\sigma_{\min}(J_{\mathrm{lat}}) = 0$.
\item For a fixed piecewise-linear activation with slope $1$ on $[0, \infty)$ and fixed slope $c \in (0, 1)$ on $(-\infty, 0)$ (such as LeakyReLU or the unscaled PL-prox activation with $c = 1/7$ in Appendix~\ref{app:jacobian-experiment}), setting $\mathcal W^\ell = 0$, $b^\ell = 0$, and taking $z^0$ with a negative coordinate $z_i^0 < 0$ keeps $z_i^\ell = c^\ell z_i^0 < 0$ at every layer (strictly away from the kink), yielding $\|J_\ell - I\| = 1 - c$ and $\sigma_{\min}(J_{\mathrm{lat}}) \le c^L \to 0$ as $L \to \infty$.
\item For the logistic sigmoid $\sigma(x) = (1 + e^{-x})^{-1}$ ($C^\infty$ everywhere with $0 < \sigma'(x) \le 1/4$), taking $\mathcal W^\ell = 0$ and $b^\ell = 0$ yields $\|J_{\mathrm{lat}}\| \le 4^{-L} \to 0$ for every $z^0 \in \RR^d$.
\end{itemize}

\subsection{Mechanism of Theorem~\ref{thm:jacobian} and Architectural Comparison}

Under Assumption~\ref{ass:global} and~\eqref{eq:smooth},~\eqref{eq:dsigma}--\eqref{eq:Qbound} in Appendix~\ref{app:jacobian-proofs} show that each step-dependent resolvent activation $\sigma_\gamma^\ell = (I - \gamma \alpha^\ell \psi)^{-1}$ satisfies at $u = \sigma_\gamma^\ell(x)$,
\[
D\sigma_\gamma^\ell(x) = \bigl(I - \gamma \alpha^\ell D\psi(u)\bigr)^{-1},
\qquad \|D\sigma_\gamma^\ell(x)\| \le 1,
\qquad \|D\sigma_\gamma^\ell(x) - I\| \le \gamma \overline\alpha M_\psi.
\]
Because the stage scale satisfies $\gamma = O(h)$ in all four schemes, each implicit activation acts as $I + O(h)$ on perturbations.
In Scheme~IV, writing the internal residual branch as $F_{\ell, h}(z) = \mathcal W_2^\ell \sigma_h^\ell(\mathcal W_1^\ell z + b_1^\ell) + b_2^\ell$, nonexpansiveness of the inner resolvent and boundedness of the linear operators imply a uniform bound on $D F_{\ell, h}$; the chain rule then gives
\[
D\Phi_{\ell, h}^{\mathrm{IV}}(z)
= D\sigma_h^\ell\bigl(z + h F_{\ell, h}(z)\bigr)\bigl(I + h D F_{\ell, h}(z)\bigr)
= I + O(h).
\]
Thus, even while retaining the post-addition activation position, the outer resolvent transmits perturbations in all directions up to $O(h)$. Similarly, in Scheme~I (without an external skip), composing $(I + h \mathcal W^\ell)$ with $\sigma_h^\ell$ yields $D\Phi_{\ell, h}^{\mathrm{I}}(z) = D\sigma_h^\ell(\cdot)(I + h \mathcal W^\ell) = I + O(h)$, and in Schemes~II--III parallel branch averaging and stage-scaled resolvents preserve the same $I + O(h)$ property. Table~\ref{tab:jacobian-arch-summary} summarizes the resulting architectural comparison.

\begin{table}[htbp]
\caption{Comparison of latent-state Jacobian guarantees under fixed-horizon depth refinement ($h = T/L \to 0$).}
\label{tab:jacobian-arch-summary}
\centering
\small
\setlength{\tabcolsep}{4pt}
\begin{tabular}{@{}>{\raggedright\arraybackslash}p{4.0cm}cc>{\raggedright\arraybackslash}p{4.6cm}@{}}\toprule
Architecture family & $\|J_\ell - I\| \le Kh$ & Bounds $[e^{-2KT}, e^{KT}]$ & Mechanism / failure mode \\\midrule
PlainNet (fixed activation) & No ($\Omega(1)$) & No & Fixed $D\sigma \neq I + O(h)$; rank loss or $c^L, 4^{-L}$ decay \\
Unscaled ResNet ($z + F_\ell(z)$) & No ($O(1)$) & No & Missing $h = T/L$ scaling; zero, decay, or blowup \\
Post-ReLU ResNet (fixed outer ReLU, even with $h$) & No ($\Omega(1)$) & No & Fixed outer activation truncates the skip ($\sqrt{2}$ example) \\
Step-scaled unactivated-outer ResNet ($z + h F_\ell(z)$) & Yes & Yes & Requires unactivated identity skip (bounded $\|DF_\ell\|$) \\
\textbf{Schemes~I--IV (step-scaled + resolvent)} & \textbf{Yes} & \textbf{Yes} & \textbf{Step-scaled resolvent extends guarantee to feedforward \& post-activation blocks} \\
\bottomrule\end{tabular}
\end{table}

Theorem~\ref{thm:jacobian} bounds perturbations of the initial latent state and gradients backpropagated to that state; at a fixed finite horizon $T$, the composed Jacobian $J_{\mathrm{lat}}$ may still lie at a finite distance from the identity, as quantified by $\|J_{\mathrm{lat}} - I\| \le e^{KT} - 1$.

\subsection{Alignment with the Step-Refinement Diagnostics}

Table~\ref{tab:jacobian-controls} in Appendix~\ref{app:jacobian-experiment} numerically tests the single-layer deviation $E_s(h) = \|D\Phi_h^s(z) - I\|$ across 18 fixed operator--state samples ($d = 16$, $\lambda = 0$). With the step-scaled piecewise-linear resolvent (negative slope $(1 + 6\gamma)^{-1} \to 1$), all four schemes exhibit first-order decay to the identity as $h \to 0$, whereas replacing only the activation with fixed unscaled PL-prox (constant negative slope $1/7$) or fixed GELU leaves $E_s(2^{-14})$ at $O(1)$---for instance, stalling at the exact negative-branch value $1 - 1/7 = 6/7 \approx 0.8571$ under fixed PL-prox in Schemes~I and~IV (see Table~\ref{tab:jacobian-controls} for all four schemes).

The three lines of evidence answer distinct questions: the counterexamples in this appendix prove that omitting step-size scaling or using fixed activations (including fixed post-ReLU and PlainNet) invalidates uniform near-identity and depth-independent lower bounds; Theorem~\ref{thm:jacobian} establishes those bounds for Schemes~I--IV under smooth dissipative nonlinearities; and Table~\ref{tab:jacobian-smooth} (full-depth trajectories) together with Tables~\ref{tab:jacobian-single-layer}--\ref{tab:jacobian-controls} (single-layer activation controls) verify the predicted stability and $O(h)$ versus $O(1)$ contrast numerically on fixed random operators. Because these synthetic refinement diagnostics do not track end-to-end weight optimization, their entries should not be interpreted directly as vanishing-gradient rates for trained fixed-depth networks.

\clearpage
\section{Supplementary Experimental Results and Implementation Details}
\label{app:experiment-details}

This appendix collects the complete implementation details and supplementary controls supporting Section~\ref{sec:numerics}: dataset generation and optimization schedules, LayerNorm vs.\ Affine and checkpoint comparisons, external-baseline configurations, and the activation controls for the Jacobian step-refinement test.

\subsection{Datasets, Architectures, and Optimization}

Below we record the exact data splits, block formulas, and training schedules for the 1D PDE, periodic NS, and four-plane MHD benchmarks.

\paragraph{1D Burgers and advection.}
Initial conditions on $[0, 2\pi)$ combine four random sine modes with mode-$k$ amplitudes uniform on $[-0.25, 0.25]/k$ and independent uniform phases (128 grid points; 256 samples split 204/25/27 into train/validation/test with data seed 2026 and split seed 42; only the training and validation splits are used in Tables~\ref{tab:pde-burgers}--\ref{tab:pde-advection}). Burgers targets at $t = 0.5$ are computed via a 2048-point Cole--Hopf spectral solver; advection targets use exact Fourier translation.

All 1D models use width 16, circular convolutions of kernel size 3, shared $1 \times 1$ input/output projections, and six hidden convolutions ($T = 1$, giving $h = 1/6$ for six single-operator blocks and $h = 1/3$ for three two-operator blocks). Schemes~II and~III set $\lambda = 1$; Scheme~III uses the bias specialization $b_1 = 0$ (4801 parameters vs.\ 4849 for the other models). LogProx solves $u + c \log u = x$ with $c = h$ via 40 iterations in logarithmic coordinates (corresponding in~\eqref{eq:implicit-relation} to $\alpha = 1, 1/2, 3/2, 1$ for Schemes~I--IV, respectively). Training uses AdamW (zero weight decay), batch size 32, single precision (FP32), fixed learning rates $\eta \in \{0.001, 0.003\}$, and MSE loss over 6000 epochs.

Without BN, the control blocks read:
\begin{align*}
\text{PlainNet:}\quad & z^+ = \sigma(\mathcal F_1(z)), &
\text{ResNet:}\quad & z^+ = z + \sigma(\mathcal F_1(z)), \\
\text{Scheme IV:}\quad & z^+ = \sigma\bigl(z + \mathcal F_2(\sigma(\mathcal F_1(z)))\bigr), &
\text{PreAct ResNet:}\quad & z^+ = z + \mathcal F_2\bigl(\sigma(\mathcal F_1(\sigma(z)))\bigr).
\end{align*}
In the 6000-epoch experiments, PlainNet, ResNet, and Scheme~IV apply standard post-convolution BN ($\epsilon = 10^{-5}$, momentum $0.1$), PreAct ResNet uses BN--activation--convolution, and Schemes~I--III apply pre-scaling BN as $a\,\mathrm{BN}(\mathcal W z)$ ($a = h$ for Scheme~I, $a = 2h$ for Schemes~II--III; Scheme~III fixes the BN shift to zero and adds $a b_2$ after the second BN). Input/output layers are unnormalized.

\paragraph{Periodic Navier--Stokes.}
The NS benchmark~\cite{li2021fourier} (file \texttt{NavierStokes\_V1e-5\_N1200\_T20}) comprises 1200 vorticity trajectories ($64 \times 64$, $\nu = 10^{-5}$, 20 frames each), split 1000/100/100 into train/validation/held-out test and normalized by a single training-split scale. Training uses all 19 adjacent-frame pairs per trajectory (594 updates/epoch at batch size 32); validation predicts frames 10--19 autoregressively from frame 9. All MgNO models~\cite{he2024mgno} use width 32, one input block, four hidden V-cycle operators over grids $64, 32, 16, 8, 4$ with pre-smoothing counts $(1, 1, 1, 2, 2)$ and no post-smoothing, and an outer physical-state residual readout $\widehat x_{t+1} = x_t + \mathcal R z$ (2,883,300 parameters). Writing $\mathcal F_j$ for a multigrid operator, the hidden updates are $\sigma(\mathcal F_j(z))$ (PlainNet, the original MgNO update), $z + \sigma(\mathcal F_j(z))$ (ResNet), $\sigma(z + \mathcal F_2(\sigma(\mathcal F_1(z))))$ (Scheme~IV, two paired blocks), and $z^+ = [z + \sigma(z + 2\mathcal F_j(z))]/2$ initialized from $z = (u + \sigma(u))/2$ (Scheme~II). Optimization uses AdamW (weight decay $10^{-4}$, $\epsilon = 10^{-8}$) with a two-phase per-step cosine schedule: $5 \times 10^{-4} \to 5 \times 10^{-6}$ over epochs 1--100, restarted to $5 \times 10^{-5} \to 5 \times 10^{-6}$ over epochs 101--300 while retaining model parameters and AdamW moments across the epoch-100 boundary. Paired GELU vs.\ PL-prox comparisons for ResNet and Scheme~IV were run on matched hardware.

\paragraph{Four-plane MHD.}
The pinned \texttt{MHD\_64} release~\cite{well-mhd,cats} contains 97 trajectories (77/10/10 official split across ten Mach-number regimes, 100 frames at $64^3$, seven channels). One of the four $y$--$z$ planes ($x = 0, 16, 32, 48$) is sampled per trajectory each epoch in rotation ($77 \times 99 = 7623$ pairs/epoch, 239 updates/epoch at batch size 32), while evaluation rolls out 20 steps across all four planes from starting frames 10, 40, and 70. MgNO models share the NS backbone configuration with seven-channel input/output (2,907,684 parameters) and minimize the mean of the seven channelwise relative $L^2$ losses using Adam (cosine decay over epochs 1--100, constant rate $5 \times 10^{-6}$ over epochs 101--300).

\FloatBarrier
\subsection{Normalization and Checkpoint Comparisons}
\label{app:ns-normalization}

Table~\ref{tab:ns-normalization} isolates the effect of replacing LayerNorm with spatially indexed Affine scaling at fixed Scheme~II and PL-prox on NS, showing consistent $8.60\%$--$9.18\%$ reductions across all three paired seeds.

\begin{table}[htbp]
\caption{NS LayerNorm vs.\ Affine comparison at fixed Scheme~II and PL-prox ($E_{10}$ averaged over epochs 280--300; paired seeds on identical hardware). Bold marks the lower error per seed.}
\label{tab:ns-normalization}
\centering
\begin{tabular}{@{}lrrr@{}}\toprule
Configuration & Seed 33 & Seed 44 & Seed 55 \\\midrule
LayerNorm & 0.0543 & 0.0548 & 0.0552 \\
Affine    & \textbf{0.0493} & \textbf{0.0499} & \textbf{0.0504} \\
Paired reduction & $9.18\%$ & $8.91\%$ & $8.60\%$ \\
\bottomrule\end{tabular}
\end{table}

Table~\ref{tab:mhd-checkpoints} summarizes validation averages and epoch-100 vs.\ epoch-300 test checkpoints for all ten MgNO configurations on MHD. As shown in Table~\ref{tab:mhd-checkpoints}, continuing training at constant rate $5 \times 10^{-6}$ from epoch 100 to 300 yields small refinements for the leading residual models (mean $E_{20}$ decreases by $1.6 \times 10^{-4}$ for both Scheme~IV/PL-prox and Scheme~II/PL-prox). On seed 33, the same continuation reduces Flowers' test $E_{20}$ by $0.91\%$ ($0.6689 \to 0.6628$) while slightly increasing Walrus's error by $0.51\%$ ($0.6787 \to 0.6822$).

\begin{table}[htbp]
\caption{Four-plane MHD validation (epochs 280--300 average) and test errors at epochs 100 and 300 across seeds 33, 44, and 55 (seven-channel joint relative $L^2$). Bold marks the lowest mean per column.}
\label{tab:mhd-checkpoints}
\centering
\setlength{\tabcolsep}{4pt}
\begin{tabular}{@{}llrrc@{}}\toprule
Architecture & Activation & Val.\ 300 & Test 100 & Test 300 \\\midrule
PlainNet + LayerNorm & GELU    & 0.8258 & 0.8282 & $0.8288\pm0.0399$ \\
PlainNet + LayerNorm & PL-prox & 0.6849 & 0.6905 & $0.6888\pm0.0047$ \\
PlainNet + Affine    & GELU    & 0.7772 & 0.7919 & $0.7922\pm0.0013$ \\
PlainNet + Affine    & PL-prox & 0.7771 & 0.7920 & $0.7921\pm0.0011$ \\
ResNet + Affine      & GELU    & 0.6555 & 0.6612 & $0.6604\pm0.0023$ \\
ResNet + Affine      & PL-prox & 0.6557 & 0.6620 & $0.6611\pm0.0028$ \\
Scheme IV + Affine   & GELU    & 0.6567 & 0.6648 & $0.6630\pm0.0066$ \\
Scheme IV + Affine   & PL-prox & \textbf{0.6535} & \textbf{0.6587} & $\mathbf{0.6586\pm0.0023}$ \\
Scheme II + Affine   & GELU    & 0.6624 & 0.6674 & $0.6662\pm0.0028$ \\
Scheme II + Affine   & PL-prox & 0.6541 & 0.6589 & $0.6587\pm0.0032$ \\
\bottomrule\end{tabular}
\end{table}

\subsection{External-Baseline Configurations}
\label{app:external-details}

Both external baselines are sized to match the 2.9M MgNO parameter budget and trained from newly initialized weights under the identical MHD data split, four-plane rotation, loss, and schedule (cosine over epochs 1--100; constant rate $5 \times 10^{-6}$ over epochs 101--300, restoring both weights and Adam states after verifying 23,900 updates and matching epoch-100 validation loss):
\begin{itemize}
    \item \textbf{Flowers}~\cite{flower-code} with 2,938,679 parameters: four encoder--decoder levels, lifting width 66, 11 attention heads, and 11 groups. Flowers' spatial sampling backward kernel can emit a nondeterminism warning, so a fixed seed does not guarantee bitwise reproducibility.
    \item \textbf{Walrus}~\cite{walrus-code} with 2,908,315 parameters: hidden width 224, intermediate width 56, four processor blocks, four heads, feedforward width 880, and an environment-compatible root mean square (RMS) normalization adapter.
\end{itemize}
The shared evaluation script exports ten condition-level 20-step error curves per model whose averages reproduce every test mean in Table~\ref{tab:external-baselines} to within $10^{-6}$.

\FloatBarrier
\subsection{Protocol, Single-Layer Step Refinement, and Activation Controls for the Jacobian Test}
\label{app:jacobian-experiment}

This subsection documents the random sampling, numerical-differentiation checks, single-layer asymptotic step-refinement table ($h = 1/2 \to 2^{-14}$), and activation controls supporting Section~\ref{sec:jacobian-experiment}. For each seed (33, 44, 55), two independent $16 \times 16$ standard Gaussian matrices are normalized to unit spectral norm, two bias vectors are drawn as $0.1 \mathcal N(0, I)$, and six input states are drawn from $\mathcal N(0, I)$ with their first two coordinates fixed to $-0.75$ and $0.75$. Schemes~I, II, and~IV use the sampled biases while Scheme~III uses zero biases (a valid specialization of~\eqref{eq:layerIII}); all samples are held fixed across depths, step sizes $h = 2^{-j}$ ($j = 1, \ldots, 14$), and activation controls. The smooth implicit stage $u + 6\gamma \tanh u = x$ is solved by safeguarded Newton iteration to residual tolerance $2 \times 10^{-14}$ (maximum residual below $2.1 \times 10^{-14}$) with derivative $[1 + 6\gamma(1 - \tanh^2 u)]^{-1}$, and checked against coordinatewise central differences (perturbation $10^{-5}$) at $h \in \{1/2, 2^{-10}, 2^{-14}\}$ across all 18 samples and four schemes (plus $\lambda = 1$ for Schemes~II--III; 324 checks total, maximum relative discrepancy $4.2 \times 10^{-9}$).

Table~\ref{tab:jacobian-single-layer} records the single-layer median deviation $\widetilde E_s(h) = \operatorname{median}\|D\Phi_h^s(z) - I\|$ for the smooth resolvent ($\psi = -6\tanh$, $\alpha = 1$, $\lambda = 0$) across $h \in \{1/2, 2^{-10}, 2^{-14}\}$ together with the observed finest-step convergence order $p_s = \log_2[\widetilde E_s(2^{-13}) / \widetilde E_s(2^{-14})]$; repeating with $\lambda = 1$ yields orders $0.9991$ (Scheme~II) and $0.9995$ (Scheme~III).

\begin{table}[htbp]
\caption{Single-layer smooth step-refinement test: median $\|D\Phi_h^s(z) - I\|$ across 18 operator--state samples ($\psi = -6\tanh$, $\alpha = 1$, $\lambda = 0$). Observed orders use the two finest steps ($h = 2^{-13}, 2^{-14}$).}
\label{tab:jacobian-single-layer}
\centering
\begin{tabular}{@{}lrrrr@{}}\toprule
Scheme & $h = 1/2$ & $h = 2^{-10}$ & $h = 2^{-14}$ & Order \\\midrule
Scheme I   & $8.240\times 10^{-1}$ & $5.936\times 10^{-3}$ & $3.729\times 10^{-4}$ & 0.9995 \\
Scheme II  & $4.728\times 10^{-1}$ & $5.904\times 10^{-3}$ & $3.728\times 10^{-4}$ & 0.9990 \\
Scheme III & $8.198\times 10^{-1}$ & $6.049\times 10^{-3}$ & $3.798\times 10^{-4}$ & 0.9996 \\
Scheme IV  & $7.577\times 10^{-1}$ & $5.838\times 10^{-3}$ & $3.668\times 10^{-4}$ & 0.9995 \\
\bottomrule\end{tabular}
\end{table}

As activation controls on the identical affine stages, we replace the smooth resolvent with: (i) the step-scaled piecewise-linear resolvent $\sigma_\gamma(x) = x$ ($x \ge 0$), $x/(1 + 6\gamma)$ ($x < 0$) corresponding to $\psi(x) = -6\min(x, 0)$ (nonsmooth at zero, though no sampled input lands within $1.6 \times 10^{-5}$ of the kink); (ii) fixed, unscaled PL-prox (slope $1/7$ on negative inputs); and (iii) fixed GELU. As reported in Table~\ref{tab:jacobian-controls}, the step-scaled piecewise-linear resolvent retains clean first-order convergence to the identity, whereas both fixed activations leave $O(1)$ Jacobian deviations at $h = 2^{-14}$.

\begin{table}[htbp]
\caption{Single-layer activation controls ($\lambda = 0$): median $\|D\Phi_h^s(z) - I\|$ at $h = 2^{-14}$. Observed order applies to the step-scaled piecewise-linear resolvent (Scaled PL) over $h = 2^{-13}, 2^{-14}$.}
\label{tab:jacobian-controls}
\centering
\setlength{\tabcolsep}{5pt}
\begin{tabular}{@{}lrrrr@{}}\toprule
Scheme & Scaled PL & Order & Fixed PL-prox & Fixed GELU \\\midrule
Scheme I   & $3.937\times 10^{-4}$ & 0.9995 & 0.8571 & 1.1236 \\
Scheme II  & $3.935\times 10^{-4}$ & 0.9990 & 0.4286 & 0.5618 \\
Scheme III & $4.040\times 10^{-4}$ & 0.9995 & 0.9184 & 1.0260 \\
Scheme IV  & $3.805\times 10^{-4}$ & 0.9995 & 0.8571 & 1.1236 \\
\bottomrule\end{tabular}
\end{table}

\clearpage
\bibliography{ref}

\end{document}